\documentclass[10pt,twocolumn,letterpaper]{article}

\usepackage[pagenumbers]{cvpr}      
\usepackage{pifont}
\usepackage{booktabs}
\usepackage{xcolor}
\usepackage{colortbl}
\usepackage{algorithm,algpseudocode}
\usepackage{amsthm}

\newcommand{\dgain}[1]{{\scriptsize\textcolor{green!55!black}{(#1)}}}
\newcommand{\dloss}[1]{{\scriptsize\textcolor{red!70!black}{(#1)}}}
\newcommand{\dzero}[1]{{\scriptsize(#1)}}
\newcolumntype{G}{>{\columncolor{gray!15}}r}
\newcommand{\cmark}{\ding{51}}
\newcommand{\xmark}{\ding{55}}

\newcommand{\method}{\textsc{Persist}}

\definecolor{cvprblue}{rgb}{0.21,0.49,0.74}
\definecolor{persistbg}{HTML}{EAF1FB}
\usepackage[pagebackref,breaklinks,colorlinks,allcolors=cvprblue]{hyperref}

\def\confName{CVPR}
\def\confYear{2027}

\title{Beyond i.i.d. Streams: Exploiting Label Persistence in Test-Time Adaptation of Vision-Language Models}

\author{
Meghna P Ayyar$^{1,2}$ \qquad Jenny Benois-Pineau$^{1}$ \qquad Akka Zemmari$^{1}$\\[4pt]
$^{1}$LaBRI, CNRS, Univ.\ Bordeaux, UMR 5800, F-33400 Talence, France\\
$^{2}$Univ Toulouse, Toulouse INP, IRIT, CNRS, Toulouse, France\\
}

\begin{document}
\maketitle
\begin{abstract}
Test-time adaptation (TTA) enables vision-language models such as CLIP to adapt to distribution shifts using unlabelled test images.
Recent training-free adapters update their state after each image but are typically evaluated on i.i.d.\ streams, obtained by shuffling the test set.
Test images need not arrive in a random order, and consecutive images can share a label, a property we call \emph{label persistence}.
To exploit this structure, we propose \textsc{Persist}, a lightweight Bayesian filter that models label persistence with a single scalar and operates on the posterior of a frozen VLM or online adapter. \textsc{Persist} estimates label persistence online and without labels from the frozen zero-shot predictions, so that changes in the adapter's state are not mistaken for persistence. 
We evaluate \textsc{Persist} with zero-shot CLIP and four adapters across natural-shift datasets and corruption benchmarks.
It improves performance on persistent streams while keeping accuracy within $0.2$ points on the i.i.d.\ streams. Its advantage over full-transition filtering increases with the number of classes. 
\end{abstract}
    
\section{Introduction}\label{sec:intro}
Vision-language models (VLMs) such as CLIP~\cite{clip} offer a flexible alternative to task-specific classifiers. They can recognise categories specified through text without requiring labelled training data for each new task. This makes them appealing when data and conditions may change over time. However, their zero-shot predictions can become unreliable under distribution shift, motivating test-time adaptation (TTA) using unlabelled observations as they arrive. In streaming settings, where each image is classified before the next one arrives, recent methods favour training-free adaptation over the slower and more computationally expensive backpropagation-based approaches such as prompt tuning~\cite{tpt}. They keep the VLM backbone frozen and update a lightweight state across observations.

Most TTA benchmarks for VLMs construct test streams by randomly shuffling the test images, implicitly assuming that consecutive samples are independent and identically distributed (i.i.d.). Prior works~\cite{note,rotta,stata,doebler} have also considered class-sorted or non-i.i.d. streams, often as a stress test for TTA methods. In these streams, consecutive images frequently share a label, a property we refer to as \emph{label persistence}. The previous predictions may then carry useful information about the current label beyond the evidence from the current image alone. This raises a natural question: can streaming TTA for VLMs exploit label persistence, rather than predicting each label independently of the previous one?

\begin{figure}[t]
    \centering
    \includegraphics[width=\linewidth]{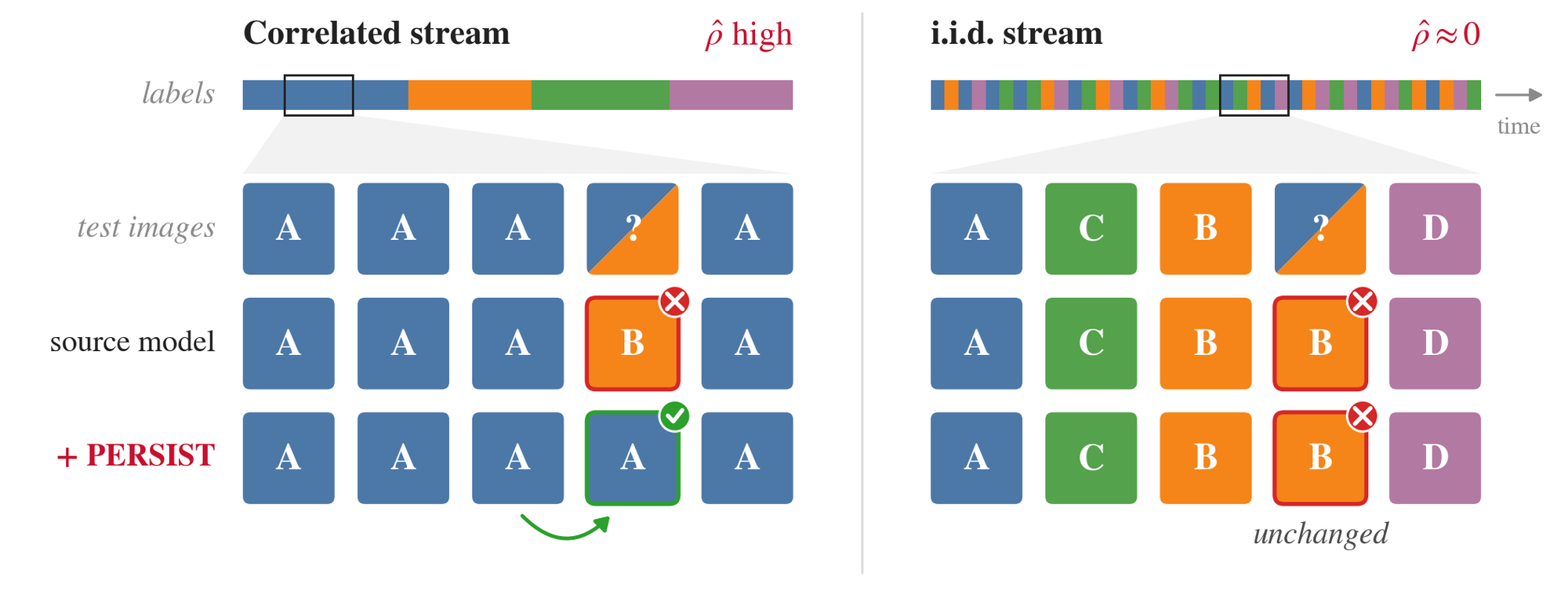}
    \caption{Illustration of the intended behaviour of \textsc{Persist}. Left: in a correlated stream, the filter estimates that labels persist and uses the previous predictions of A to resolve an ambiguous image. Right: in an i.i.d.\ stream the estimated persistence is close to zero, and the prediction should not change.}
    \label{fig:scenario}
\end{figure}

This information can thus be beneficial, but only when it is present. As \Cref{fig:scenario} illustrates, previous predictions can resolve ambiguities in a correlated stream, whereas relying on them in an i.i.d.\ stream can instead hurt performance. Exploiting label persistence therefore requires estimating its strength online and using it selectively.

Existing streaming TTA methods (referred to as adapters in this work) accumulate information from previous observations through feature caches, prototypes or class-conditional distributions, yet do not explicitly model dependencies between consecutive labels. Online label-shift methods~\cite{wu2021,bai2022,baby2023} the frequency of each class in the stream, but not the transitions between consecutive classes. Estimating these transitions from unlabelled data is challenging. In particular, an adapter's predictions are potentially unreliable for this, since an adapter that updates its state with its own pseudo-labels can make consecutive predictions agree even when the labels do not. Outside the VLM setting, OATTA~\cite{oatta} explicitly models dependencies between consecutive labels using a full transition matrix estimated online. However, with $C$ classes, estimating its $C(C-1)$ free parameters becomes increasingly difficult as $C$ increases.

We introduce \textsc{Persist}, a lightweight Bayesian filter that operates on class posteriors and can therefore be applied directly to a frozen VLM or on top of an existing online  online TTA adapter. Instead of estimating a full transition matrix, it models label persistence using a single scalar $\rho$. This scalar controls how much the previous output influences the current prediction. We estimate $\rho$ online and without labels, using the agreement between consecutive frozen zero-shot posteriors, corrected for chance agreement and normalised by their self-agreement. As these posteriors come from the frozen model, changes in the adapter's state are not mistaken for temporal persistence. The resulting estimate controls a Bayesian filtering step applied to the adapter's posterior, without gradients or modifications to the adapter state.

Our contributions are as follows:
\begin{itemize}
\item We investigate how label persistence can be exploited in streaming VLM TTA, and identify that existing VLM TTA methods, not only the adapters evaluated in this work, do not explicitly model transitions between consecutive labels.
\item We propose \textsc{Persist}, a single-parameter persistence filter with a label-free online estimator based on frozen zero-shot posteriors. It can be plugged into existing TTA VLM adapters that produce a class posterior, without dataset- or stream-specific hyperparameters.
\item We evaluate \textsc{Persist} across standard natural-shift and corruption benchmarks, under stream conditions ranging from i.i.d.\ to strong label persistence, using zero-shot predictions and representative TTA adapters. We compare against alternative filtering strategies and show that \textsc{Persist} preserves baseline performance on i.i.d.\ streams while improving the evaluated adapters under label persistence.
\end{itemize}
\section{Related Work} \label{sec:related_work}
Test-time adaptation (TTA) aims to adapt a pre-trained model to the unlabelled test data whose distribution may differ from that of the training data. In the source-free setting, adaptation is performed without access to the source data. Conventional TTA methods typically update selected model parameters, such as the normalisation layers, using unsupervised objectives such as entropy minimisation~\cite{tent,eata,sar} or pseudo-label consistency~\cite{cotta}.

\textbf{Test-Time Adaptation for VLMs}
Recent work extends TTA to vision-language models (VLMs), aiming to improve zero-shot predictions using unlabelled test data. The TTABC benchmark~\cite{ttabc} groups the TTA methods based on what they update at test time. We focus on two categories relevant to our work. \emph{Parameter-based} methods optimise test-time parameters through gradient-based optimisation. Many methods fine-tune the text prompt based on the augmented views of each image (TPT~\cite{tpt}, DiffTPT~\cite{difftpt}, C-TPT~\cite{ctpt}, RLCF~\cite{rlcf}), while others update the normalisation layers of the encoders (CLIPArTT~\cite{clipartt}, WATT~\cite{watt}, BATCLIP~\cite{batclip}), or learn the residuals of evolving prototypes (DPE~\cite{dpe}). \emph{State-based} methods keep the model parameters frozen and instead accumulate information from the test stream to improve subsequent predictions. They maintain different types of external states, such as caches of confident test features (TDA~\cite{tda}, DMN~\cite{dmn}, BoostAdapter~\cite{boostadapter}), a prototype per class (PTA~\cite{pta}), class embeddings with adaptive class priors (BCA~\cite{bca}), or a Gaussian distribution of visual features per class (DOTA~\cite{dota}, OGA~\cite{oga}, FreeTTA~\cite{freetta}, ADAPT~\cite{adapt}).

\begin{figure*}
    \centering
\includegraphics[width=0.75\textwidth]{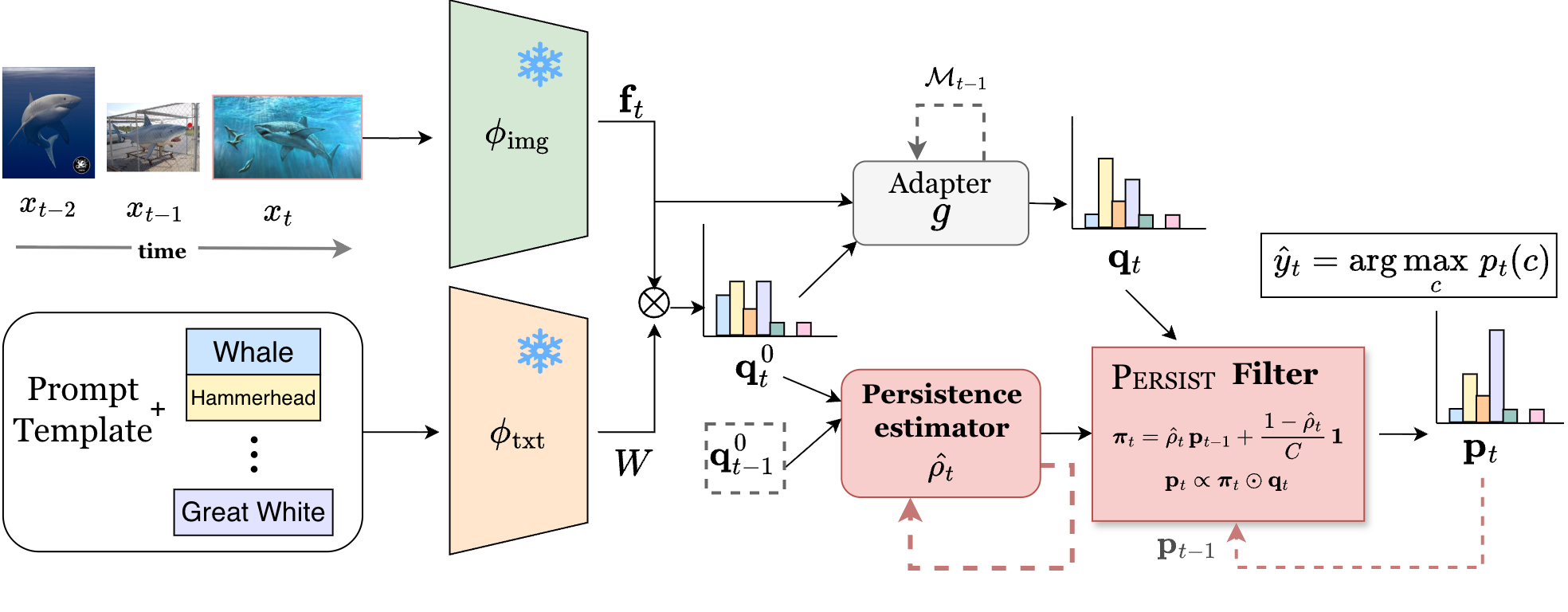}
\caption{\textbf{Overview of \method}: At test time, a frozen VLM and any training-free adapter $g$ (grey) predict each image from the stream. \method\ (red) adds a label-free estimate $\hat\rho_t$ of how strongly labels persist along the stream, and a filter that uses it to combine the adapter's posterior with the previous output. $\otimes$: cosine similarity followed by the softmax. Dashed arrows carry values from the previous step, including the running averages of the estimator.}
\label{fig:framework}
\end{figure*}
Beyond the type of state they maintain, VLM TTA methods also differ in how they process test samples. Transductive methods process multiple test samples jointly (for e.g.\ TransCLIP~\cite{transclip} and batch-based variants of StatA~\cite{stata}), while online methods update their state as individual samples arrive on the stream. We focus on online state-based methods that classify each image from a single view in one forward pass, without gradient computation or additional augmented views, for a computationally lightweight streaming inference. Consequently, we do not consider the methods that rely on multiple augmented views of each image or on test-time optimisation, such as DMN~\cite{dmn}, BoostAdapter~\cite{boostadapter} and DPE~\cite{dpe}. Within this setting, we select four representative adapters, TDA~\cite{tda}, PTA~\cite{pta}, BCA~\cite{bca} and DOTA~\cite{dota}. This selection is not exhaustive but covers complementary approaches of state-based online TTA adapters. Although they accumulate information across observations, they don't  explicitly condition their current prediction on the preceding image's label.

\textbf{TTA beyond i.i.d.\ streams}
Temporal correlation in the test stream has mainly been studied as a cause of failure for TTA, and many methods adopt different strategies to reduce its effect on adaptation performance. NOTE~\cite{note} combines instance-aware normalisation with prediction-balanced sampling. RoTTA~\cite{rotta} proposes a robust normalisation, a category-balanced memory bank and time-aware reweighting for the same goal. UnMix-TNS~\cite{unmix} further addresses temporal label correlation by decomposing and updating test-time normalisation statistics. 

For VLMs, StatA~\cite{stata} considers non-i.i.d.\ test batches with a varying number of effective classes per batch, and introduces a statistical regularisation term to preserve the pre-trained model's knowledge. Döbler et al.~\cite{doebler} observed that only two of the TTA methods they evaluated, originally designed for vision-only models, adapted CLIP stably when the stream was sorted by class. These findings motivate a closer look at how the label structure of the stream affects VLM adaptation. Rather than treating label persistence as a problem to mitigate, we investigate whether it can provide a useful signal for VLM TTA.

\textbf{Label dependence and filtering}
Online label-shift methods~\cite{wu2021,bai2022,baby2023} estimate the changing marginal class frequencies from unlabelled test observations, but do not explicitly model dependencies between consecutive labels. Other approaches model temporal dynamics in the feature space. STAD~\cite{stad} uses a probabilistic state-space model to infer time-evolving class prototypes that serve as the dynamic classification head. BayesTTA~\cite{bayestta} incrementally estimates class-conditional Gaussian feature distributions and uses Gaussian discriminant analysis (GDA) to obtain calibrated predictions. The closest related approach is OATTA~\cite{oatta}, which refines predictions through recursive Bayesian estimation using an online-estimated transition matrix, with a likelihood-ratio gate to suppress unreliable temporal updates. In contrast, with \textsc{Persist} we estimate the label persistence directly from the frozen zero-shot model's posterior and use this estimate to filter the posterior produced by a TTA adapter. This avoids estimating a full transition matrix and separates persistence estimation from the evolving state of the adapter.

\section{Methodology} \label{sec:methodology}

\subsection{Preliminaries}\label{sec:prelim}
We consider a frozen CLIP model operating on a stream where test images arrive one at a time $\{x_t\}_{t=1}^{T}$, unlike methods that adapt on batches of test images~\cite{lame,stata}. At step $t$, a method must predict the label $y_t\in\{1,\dots,C\}$ from $x_{1:t}$ only, without access to any labels. The image encoder maps $x_t$ to a normalised feature $\mathbf f_t\in\mathbb R^{E}$, and the normalised text embeddings $\mathbf w_c$ of the $C$ class prompts form the classifier $\mathbf W\in\mathbb R^{C\times E}$.
The zero-shot class posterior is given by
\begin{equation}
q_t^0(c)=\operatorname{softmax}_{c}\big(\tau\cos(\mathbf{w}_c,\mathbf{f}_t)\big)
    \label{eq:zeroshot}
\end{equation}
where $\tau$ denotes CLIP's logit scale. 

\paragraph{Setup of TTA adapters} Training-free TTA adapters maintain a state $\mathcal{M}_t$, updated from unlabelled test samples, and map the current feature and the previous state to a posterior and a new state,
\begin{equation}
(\mathbf q_t,\,\mathcal{M}_t)=g(\mathbf f_t,\,\mathcal{M}_{t-1}),
\label{eq:adapter}
\end{equation}
where $g$ denotes the adaptation procedure. Depending on the method, $\mathcal{M}_t$ can, for example, be a cache of confident features~\cite{tda, dpe}, class prototypes~\cite{pta}, class embeddings with a class prior~\cite{bca}, or class-conditional Gaussians~\cite{dota, oga}. Without a state, $g$ reduces to the zero-shot model, $\mathbf q_t=\mathbf q^0_t$. In the rest of the paper, we denote by $\mathbf q^0_t$ the frozen zero-shot posterior and by $\mathbf q_t$ the adapter's (TTA method) posterior, and by $q(c)$ the $c$-th entry of a vector $\mathbf q$.

\subsection{Streaming TTA as Bayesian filtering}\label{sec:hmm}
Streaming TTA is usually evaluated on i.i.d.\ streams, where the previous label carries no information about the current one, whereas under label persistence it does. Existing adapters accumulate information from the stream in their state $\mathcal{M}_t$, but predict each label without considering the previous one. To exploit label persistence, we view streaming TTA as Bayesian filtering~\cite{markov}, which models the transition between consecutive labels explicitly. 

Specifically, we model the sequence of labels as a first-order Markov chain with transition matrix $\mathbf{A}\in[0,1]^{C\times C}$, where $[\mathbf{A}]_{c'c}=P(y_t=c\mid y_{t-1}=c')$~\cite{markov}. We also assume that each image, given its label, is independent of all other images and labels $p(x_t \mid y_{1:T}, x_{1:t-1}, x_{t+1:T}) = p(x_t \mid y_t)$. We predict $y_t$ from its posterior given the images observed so far, $p_t(c)=P(y_t=c\mid x_{1:t})$, which is computed online by the forward recursion~\cite{markov}, 
\begin{equation}
\begin{aligned}
\pi_t(c) &= \sum_{c'=1}^{C}\underbrace{[\mathbf{A}]_{c'c}}_{\text{transition}}\,p_{t-1}(c'),\\
p_t(c) &\propto \underbrace{p(x_t\mid y_t=c)}_{\text{likelihood}}\,\pi_t(c),
\end{aligned}
\label{eq:factor}
\end{equation}
where $\pi_t(c)=P(y_t=c\mid x_{1:t-1})$ is the prior of $y_t$ before $x_t$ is observed, $p(x_t\mid y_t=c)$ is the likelihood of the current image, and the recursion starts from the uniform posterior $\mathbf{p}_0=\tfrac{1}{C}\mathbf{1}$, since no image has been observed at $t=0$.

In practice, the likelihood $p(x_t\mid y_t=c)$ is unknown. Under a uniform class prior, Bayes' rule gives $P(y_t=c\mid x_t)\propto p(x_t\mid y_t=c)$ as a function of $c$, so a discriminative posterior can be used in place of the class-conditional likelihood~\cite{post_likelihood}. BCA~\cite{bca} accordingly uses CLIP's softmax as a likelihood and we do the same with the adapter's prediction posterior $\mathbf{q}_t$ as a likelihood proxy, which turns the update in \eqref{eq:factor} into
\begin{equation}
\mathbf{p}_t=\frac{\boldsymbol{\pi}_t\odot\mathbf{q}_t}{\mathbf{1}^\top(\boldsymbol{\pi}_t\odot\mathbf{q}_t)},
\label{eq:update}
\end{equation}
with $\odot$ the element-wise product. For independent, uniformly distributed labels, $\boldsymbol{\pi}_t=\mathbf{1}/C$ and $\mathbf{p}_t=\mathbf{q}_t$ and the filter returns the adapter unchanged. 

\Cref{eq:factor} has two factors that a test-time method can adapt: the likelihood and the transition. TTA adapters use different ways to refine the likelihood through their state. Label-shift methods estimate the class marginal $\mu_c=P(y_t=c)$ using a transition with identical rows, $\mathbf{A}=\mathbf{1}\boldsymbol{\mu}^\top$, so the prior $\boldsymbol{\pi}_t=\boldsymbol{\mu}$ ignores the past. How $y_t$ depends on $y_{t-1}$, therefore remains unmodelled by existing VLM test-time adapters~\cite{bca,tda}. 

\textbf{Modelling label persistence} We model the transition as a mixture of the two extremes of label persistence, the identity matrix $\mathbf{I}$, under which the label never changes, and the uniform matrix $\frac{1}{C}\mathbf{1}\mathbf{1}^\top$, under which consecutive labels are independent:
\begin{equation}
\mathbf{A}_\rho=\rho\,\mathbf{I}+(1-\rho)\,\frac{1}{C}\mathbf{1}\mathbf{1}^\top,\qquad \rho\in[0,1).
\label{eq:Arho}
\end{equation}

We call $\rho$ the \emph{persistence} parameter. Since $\mathbf{A}_\rho^\top\mathbf{p}=\rho\,\mathbf{p}+\frac{1-\rho}{C}\mathbf{1}$ for any probability vector $\mathbf{p}$, the prior in \cref{eq:factor} becomes
\begin{equation}
\boldsymbol{\pi}_t=\rho\,\mathbf{p}_{t-1}+\frac{1-\rho}{C}\,\mathbf{1},
\label{eq:filter}
\end{equation}
which, together with the update in \cref{eq:update}, defines the \emph{persistence filter}.

\paragraph{Label-free estimation of persistence} The uniform component of $\mathbf{A}_\rho$ implicitly assumes balanced classes. Test streams can be unbalanced, so to relate $\rho$ to the labels of any stream, we let this component follow the class marginal $\boldsymbol{\mu}$, where $\mu_c=P(y_t=c)$ is the probability of class $c$:
\begin{equation}
\mathbf{A}_{\rho,\boldsymbol{\mu}}=\rho\,\mathbf{I}+(1-\rho)\,\mathbf{1}\boldsymbol{\mu}^\top,
\label{eq:Amu}
\end{equation}
which reduces to $\mathbf{A}_\rho$ for $\boldsymbol{\mu}=\tfrac{1}{C}\mathbf{1}$. 

We use this form only to define and estimate $\rho$. Our filter only keeps the uniform component, so that it adapts only the persistence and leaves the class marginal to the TTA adapters. Substituting \cref{eq:filter} into \cref{eq:update} gives $\mathbf{p}_t\propto\rho\,\mathbf{p}_{t-1}\odot\mathbf{q}_t+\frac{1-\rho}{C}\,\mathbf{q}_t$, so with weight $1-\rho$ the filter falls back to the adapter posterior itself, and the uniform component adds no preference for any class. Since $\mathbf q_t$ may already contain the adapter's class prior, like in the case of BCA, using $\mathbf{A}_{\rho,\boldsymbol{\mu}}$ with it would add the class marginal a second time. If each label $y_t$ is distributed according to $\boldsymbol{\mu}$, the stationary distribution of this chain, consecutive labels agree with probability $P(y_t=y_{t-1})=\rho+(1-\rho)\|\boldsymbol{\mu}\|^2$, the \emph{stay probability}, so that
\begin{equation}
\rho=\frac{P(y_t=y_{t-1})-\|\boldsymbol{\mu}\|^2}{1-\|\boldsymbol{\mu}\|^2},
\label{eq:identity}
\end{equation}
the agreement of consecutive labels beyond the chance agreement $\|\boldsymbol{\mu}\|^2$. An i.i.d.\ stream therefore has $\rho=0$, however often its labels agree by chance.
\begin{table*}[t]
\footnotesize\setlength{\tabcolsep}{2.5pt}
\centering
\caption{Comparison of \textsc{Persist} and other filters on frozen CLIP-ZS (ViT-B/16) on the cross-domain datasets on i.i.d.\ to strongly persistent streams. \textit{Italics}: measured stay probability. Accuracy and change relative to CLIP-ZS (i.i.d. block: change only), mean of three seeds. \dgain{Green}: gain of at least $0.5$ points; \dloss{red}: loss of more than $0.3$ points. \textbf{Bold}: best per stream and dataset. $^\dagger$: re-implemented}
\label{tab:t1}
\resizebox{\textwidth}{!}{%
\begin{tabular}{lrrrrrrrrrrG}
\toprule
Method & Aircraft & Caltech & Cars & DTD & EuroSAT & Flowers & Food & Pets & SUN & UCF & Avg \\
\midrule
CLIP-ZS & 24.8 & 93.7 & 66.7 & 44.0 & 48.4 & 70.7 & 85.9 & 89.1 & 66.2 & 67.4 & 65.7 \\
\midrule
\textit{i.i.d.} & {\scriptsize\textit{0.01}} & {\scriptsize\textit{0.03}} & {\scriptsize\textit{0.01}} & {\scriptsize\textit{0.02}} & {\scriptsize\textit{0.10}} & {\scriptsize\textit{0.01}} & {\scriptsize\textit{0.01}} & {\scriptsize\textit{0.03}} & {\scriptsize\textit{0.00}} & {\scriptsize\textit{0.01}} & {\scriptsize\textit{0.02}} \\
\quad + EMA0.9 & \dloss{-13.6} & \dloss{-57.0} & \dloss{-32.3} & \dloss{-24.1} & \dloss{-26.0} & \dloss{-34.4} & \dloss{-36.8} & \dloss{-51.6} & \dloss{-29.5} & \dloss{-32.1} & \dloss{-33.8} 
\\
\quad + OATTA$^\dagger$ & \dzero{+0.0} & \dzero{+0.0} & \dzero{-0.1} & \dzero{+0.0} & \dloss{-3.7} & \dzero{+0.0} & \dzero{-0.2} & \dzero{-0.2} & \dzero{+0.0} & \dzero{-0.1} & \dzero{-0.4} \\
\quad + LAME & \dloss{-2.0} & \dloss{-0.5} & \dloss{-1.9} & \dloss{-1.0} & \dloss{-8.0} & \dloss{-2.4} & \dloss{-1.7} & \dloss{-4.2} & \dloss{-0.8} & \dloss{-2.5} & \dloss{-2.5} \\

\rowcolor{persistbg}\quad + \textsc{Persist} (ours) & \dzero{-0.1} & \dzero{+0.0} & \dzero{+0.0} & \dzero{+0.0} & \dzero{-0.1} & \dzero{+0.0} & \dzero{+0.0} & \dzero{+0.0} & \dzero{+0.0} & \dzero{+0.0} & \dzero{+0.0} \\

\midrule
\textit{Dirichlet $\gamma=$1} & {\scriptsize\textit{0.05}} & {\scriptsize\textit{0.17}} & {\scriptsize\textit{0.09}} & {\scriptsize\textit{0.27}} & {\scriptsize\textit{0.99}} & {\scriptsize\textit{0.06}} & {\scriptsize\textit{0.72}} & {\scriptsize\textit{0.69}} & {\scriptsize\textit{0.13}} & {\scriptsize\textit{0.07}} & {\scriptsize\textit{0.32}} \\
\quad + EMA0.9 & 11.0\,\dloss{-13.8} & 44.0\,\dloss{-49.7} & 32.1\,\dloss{-34.6} & 20.3\,\dloss{-23.8} & \textbf{58.1}\,\dgain{+9.7} & 37.2\,\dloss{-33.5} & 44.1\,\dloss{-41.8} & 41.8\,\dloss{-47.3} & 31.7\,\dloss{-34.5} & 34.5\,\dloss{-33.0} & 35.5\,\dloss{-30.2} \\
\quad + OATTA$^\dagger$ & \textbf{24.8}\,\dzero{+0.0} & 93.7\,\dzero{+0.0} & 66.7\,\dzero{+0.0} & 44.2\,\dzero{+0.2} & 49.5\,\dgain{+1.1} & \textbf{70.8}\,\dzero{+0.0} & 89.9\,\dgain{+4.0} & 90.4\,\dgain{+1.3} & 66.3\,\dzero{+0.1} & 67.2\,\dzero{-0.3} & 66.3\,\dgain{+0.6} \\
\quad + LAME & 22.5\,\dloss{-2.3} & 93.1\,\dloss{-0.6} & 64.4\,\dloss{-2.3} & 43.3\,\dloss{-0.7} & 54.2\,\dgain{+5.8} & 67.7\,\dloss{-3.1} & 87.1\,\dgain{+1.2} & 85.2\,\dloss{-3.8} & 65.4\,\dloss{-0.8} & 64.3\,\dloss{-3.2} & 64.7\,\dloss{-1.0} \\
\rowcolor{persistbg}\quad + \textsc{Persist} (ours) & 24.8\,\dzero{+0.0} & \textbf{93.7}\,\dzero{+0.0} & \textbf{66.9}\,\dzero{+0.2} & \textbf{45.2}\,\dgain{+1.2} & 56.9\,\dgain{+8.6} & 70.7\,\dzero{-0.1} & \textbf{93.4}\,\dgain{+7.5} & \textbf{92.5}\,\dgain{+3.4} & \textbf{67.3}\,\dgain{+1.1} & \textbf{67.4}\,\dzero{-0.1} & \textbf{67.9}\,\dgain{+2.2} \\
\midrule

\textit{Dirichlet  $\gamma=$0.1} & {\scriptsize\textit{0.49}} & {\scriptsize\textit{0.48}} & {\scriptsize\textit{0.56}} & {\scriptsize\textit{0.69}} & {\scriptsize\textit{0.99}} & {\scriptsize\textit{0.43}} & {\scriptsize\textit{0.89}} & {\scriptsize\textit{0.88}} & {\scriptsize\textit{0.60}} & {\scriptsize\textit{0.53}} & {\scriptsize\textit{0.65}} \\
 \quad + EMA0.9 & 13.3\,\dloss{-11.5} & 41.9\,\dloss{-51.8} & 33.0\,\dloss{-33.6} & 30.2\,\dloss{-13.8} & \textbf{59.7}\,\dgain{+11.3} & 30.5\,\dloss{-40.2} & 70.5\,\dloss{-15.4} & 66.9\,\dloss{-22.1} & 36.3\,\dloss{-30.0} & 31.6\,\dloss{-35.9} & 41.4\,\dloss{-24.3}\\
\quad + OATTA$^\dagger$ & 23.0\,\dloss{-1.8} & 94.1\,\dzero{+0.4} & 69.3\,\dgain{+2.6} & 43.1\,\dloss{-0.9} & 52.7\,\dgain{+4.3} & 68.0\,\dloss{-2.7} & 93.5\,\dgain{+7.6} & 92.8\,\dgain{+3.7} & 67.8\,\dgain{+1.5} & 67.3\,\dzero{-0.1} & 67.2\,\dgain{+1.5} \\
\quad + LAME & 23.0\,\dloss{-1.8} & 93.5\,\dzero{-0.2} & 67.8\,\dgain{+1.1} & 44.3\,\dzero{+0.3} & 55.6\,\dgain{+7.2} & 69.3\,\dloss{-1.4} & 92.6\,\dgain{+6.7} & 90.8\,\dgain{+1.8} & 70.0\,\dgain{+3.8} & 66.5\,\dloss{-0.9} & 67.4\,\dgain{+1.7} \\
\rowcolor{persistbg}\quad + \textsc{Persist} (ours) & \textbf{26.5}\,\dgain{+1.7} & \textbf{94.4}\,\dgain{+0.8} & \textbf{72.4}\,\dgain{+5.7} & \textbf{50.8}\,\dgain{+6.8} & 56.6\,\dgain{+8.2} & \textbf{72.2}\,\dgain{+1.5} & \textbf{96.7}\,\dgain{+10.8} & \textbf{95.4}\,\dgain{+6.4} & \textbf{76.0}\,\dgain{+9.7} & \textbf{69.9}\,\dgain{+2.5} & \textbf{71.1}\,\dgain{+5.4} \\
\midrule

\textit{Dirichlet  $\gamma=$0.01} & {\scriptsize\textit{0.85}} & {\scriptsize\textit{0.83}} & {\scriptsize\textit{0.88}} & {\scriptsize\textit{0.91}} & {\scriptsize\textit{1.00}} & {\scriptsize\textit{0.82}} & {\scriptsize\textit{0.98}} & {\scriptsize\textit{0.96}} & {\scriptsize\textit{0.89}} & {\scriptsize\textit{0.87}} & {\scriptsize\textit{0.90}} \\
 \quad + EMA0.9 & 23.8\,\dloss{-1.1} & 63.1\,\dloss{-30.6} & 56.9\,\dloss{-9.7} & 45.8\,\dgain{+1.7} & \textbf{61.4}\,\dgain{+13.0} & 50.7\,\dloss{-20.0} & 91.5\,\dgain{+5.6} & 86.2\,\dloss{-2.9} & 62.8\,\dloss{-3.4} & 52.9\,\dloss{-14.5} & 59.5\,\dloss{-6.2}\\
\quad + OATTA$^\dagger$ & 31.0\,\dgain{+6.2} & 95.7\,\dgain{+2.1} & 73.0\,\dgain{+6.3} & 56.7\,\dgain{+12.7} & 53.0\,\dgain{+4.6} & 74.9\,\dgain{+4.1} & 96.1\,\dgain{+10.3} & 93.6\,\dgain{+4.5} & 67.9\,\dgain{+1.7} & 72.2\,\dgain{+4.7} & 71.4\,\dgain{+5.7} \\
\quad + LAME & 27.2\,\dgain{+2.4} & 95.2\,\dgain{+1.5} & 75.4\,\dgain{+8.7} & 48.2\,\dgain{+4.2} & 56.7\,\dgain{+8.3} & 74.5\,\dgain{+3.8} & 96.6\,\dgain{+10.7} & 94.4\,\dgain{+5.4} & 78.6\,\dgain{+12.3} & 71.1\,\dgain{+3.7} & 71.8\,\dgain{+6.1} \\
\rowcolor{persistbg}\quad + \textsc{Persist} (ours) & \textbf{31.7}\,\dgain{+6.9} & \textbf{96.5}\,\dgain{+2.9} & \textbf{79.7}\,\dgain{+13.0} & \textbf{56.9}\,\dgain{+12.9} & 56.5\,\dgain{+8.1} & \textbf{76.1}\,\dgain{+5.3} & \textbf{98.5}\,\dgain{+12.6} & \textbf{96.5}\,\dgain{+7.4} & \textbf{84.8}\,\dgain{+18.6} & \textbf{75.3}\,\dgain{+7.9} & \textbf{75.3}\,\dgain{+9.6} \\
\bottomrule
\end{tabular} }
\end{table*}
Since labels are not available at test time, we estimate the terms of \cref{eq:identity} from the posteriors. However, the zero-shot posterior depends only on the current image and provides a suitable basis for this estimation, unlike the adapter posterior $\mathbf{q}_t$, which depends on a state $\mathcal{M}_t$ updated from previous pseudo-labels. In particular, when an adapter uses its own predictions to update its state, as BCA does, prediction errors can reinforce themselves and bias the state towards a few classes~\cite{dlae}. Consecutive outputs then agree more often than their running average, and an estimate computed on them reads this as persistence. We therefore estimate the persistence from $\mathbf{q}^0_t$ alone.

 For probability vectors $\mathbf{u}$ and $\mathbf{v}$, $\langle\mathbf{u},\mathbf{v}\rangle$ is the probability that independent draws from them agree. We therefore replace the three terms of \cref{eq:identity} by agreements of the zero-shot posteriors,
\begin{equation*}
a_t=\langle\mathbf{q}^0_{t-1},\mathbf{q}^0_t\rangle,\qquad b_t=\langle\bar{\mathbf{q}}_t,\mathbf{q}^0_t\rangle,\qquad s_t=\|\mathbf{q}^0_t\|^2,
\end{equation*}
where $a_t$ measures agreement between consecutive posteriors, $b_t$ approximates the chance agreement using the mean $\bar{\mathbf{q}}_t$ of the previous posteriors $\mathbf{q}^0_1,\dots,\mathbf{q}^0_{t-1}$, and $s_t$ measures the self-agreement of the current posterior, replacing the self-agreement $1$ of a hard label. We maintain running averages of these three terms over the observed pairs, using $\bar a_t=(1-m_t)\bar a_{t-1}+m_ta_t$, with $m_t=\max\{1/(t-1),\alpha\}$, and applying the same update to $\bar b_t$ and $\bar s_t$. The persistence estimate is $\hat\rho_1=0$ and, for $t\geq2$,
\begin{equation}
\hat{\rho}_t=\left(\frac{\bar a_t-\bar b_t}{\bar s_t-\bar b_t}\right)\frac{t-1}{t-1+t_0}.
\label{eq:rhohat}
\end{equation}
For i.i.d.\ images, the expected agreement between consecutive posteriors equals their expected agreement with the mean of previous posteriors, so $\bar a_t-\bar b_t$ has zero expectation. Averaging reduces the variance of this difference, while the factor with constant $t_0>0$ further shrinks early estimates towards zero. The constant $\alpha\in(0,1)$ sets the minimum weight of a new observation. In practice, we bound $\bar s_t-\bar b_t$ below by a small constant and restrict $\hat\rho_t$ to $[0,\rho_{\max}]$, with $\rho_{\max}<1$. Negative estimates are set to zero, while the upper bound ensures that the prior assigned to every class remains at least $(1-\rho_{\max})/C$, preventing the filter from locking onto a single label.

At each step, \textsc{Persist} updates $\hat\rho_t$ with $\mathbf q^0_t$, applies the persistence filter with $\hat{\rho}_t$ to the adapter posterior $\mathbf q_t$, and predicts $\hat y_t=\arg\max_c p_t(c)$ as illustrated in \cref{fig:framework}. Both posteriors are computed using the same $\mathbf{f}_t$ (requiring no extra backbone forward pass), and $\mathbf{p}_t$ is never fed back into the adapter state, so \textsc{Persist} applies to any online TTA adapter that produces a posterior, including the zero-shot model itself.

\section{Experiments and Results}

\textbf{Dataset Details} We evaluate on the standard natural-shift benchmarks for VLM TTA~\cite{tpt,tda}. These include the four OOD variants of ImageNet~\cite{imagenet} (ImageNet-A~\cite{imageneta}, ImageNet-R~\cite{imagenetr}, ImageNet-V2~\cite{imagenetv2} and ImageNet-Sketch~\cite{imagenetsketch}) and the ten cross-domain datasets of~\cite{coop}. For robustness to common corruptions, we use the CIFAR-10-C, CIFAR-100-C and ImageNet-C~\cite{corruptions} datasets at severity 5. Each of the fifteen corruptions is a separate stream, and the adaptation is reset between streams.

\begin{figure*}
    \centering
\includegraphics[width=0.9\linewidth]{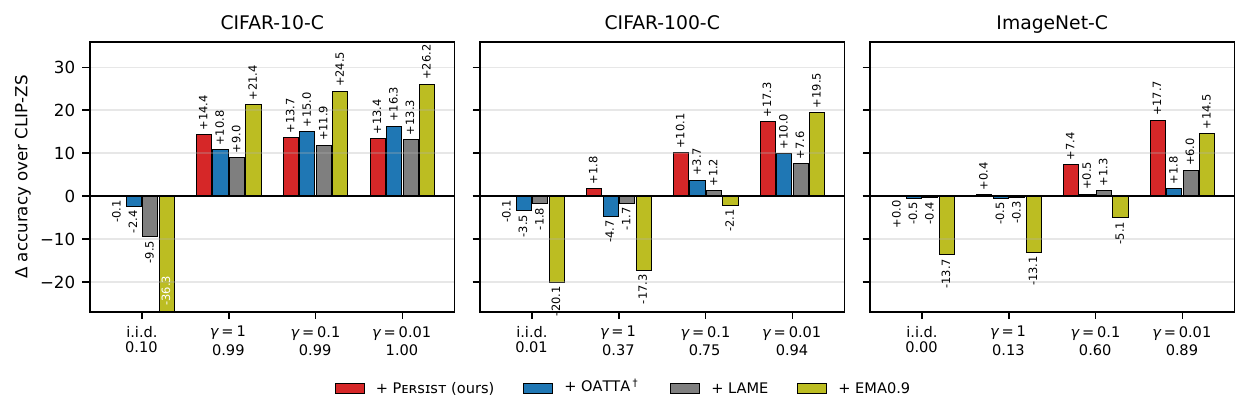}
\caption{Comparison of \textsc{Persist}, OATTA$^\dagger$, LAME and EMA0.9 on CLIP-ZS across the three corruption suites and each stream. Bars: change in accuracy relative to CLIP-ZS, mean over the fifteen corruptions across three seeds}
\label{fig:zs_corruptions}
\end{figure*}

\noindent \textbf{Stream Setup} Following~\cite{rotta}, we generate ordered streams using a Dirichlet stream generator, where smaller concentration values $\gamma$ produce longer runs of the same class. In addition to the i.i.d.\ stream, we consider $\gamma=0.1$, the default used in~\cite{note,rotta}, $\gamma=0.01$, the next value in~\cite{stata}, and $\gamma=1$ for weaker persistence. Since the resulting persistence depends on the number of classes and images per class, we also report the stay probability of each stream, defined as the fraction of consecutive images sharing the same label. This metric is computed using the true labels for reporting purposes only. Each seed generates a new stream order, and all results are averaged over three seeds.

\textbf{Baselines} We apply \textsc{Persist} to zero-shot CLIP (CLIP-ZS) and four representative training-free TTA adapters: TDA~\cite{tda} (feature cache), BCA~\cite{bca} (Bayesian class embeddings and priors), PTA~\cite{pta} (class prototypes), and DOTA~\cite{dota} (online class Gaussians). Like \textsc{Persist}, none of the four require backpropagation, augmentations and use batch size one. We also compare \textsc{Persist} with three filters that, like it, change only the output of the base model. OATTA~\cite{oatta} filters with a full $C\times C$ transition matrix estimated online; as no code is public, we re-implement it from its equations (OATTA$^\dagger$, details in the supplement). LAME~\cite{lame} adjusts the outputs of a batch, which we form from the last $64$ images. EMA0.9 averages the posteriors over time, $\mathbf p_t=0.9\,\mathbf p_{t-1}+0.1\,\mathbf q_t$. We compare with all three on CLIP-ZS and with OATTA$^\dagger$, the only one that models label transitions, on the adapters.

\textbf{Implementation Details}
All methods use the same CLIP~\cite{clip} ViT-B/16 features, no augmentations and batch size one. The zero-shot classifier uses CLIP's hand-crafted prompt ensembles~\cite{clip}, with the per-dataset prompts of TDA and BCA~\cite{tda,bca} on the natural-shift sets and CLIP's ImageNet and CIFAR prompt sets on the corruption suites. We do not use LLM-generated class descriptions.
We integrate each adapter in our pipeline using its official implementation and published per-dataset constants. All experiments were run on a single NVIDIA 48GB A40 GPU. \textsc{Persist} uses the same constants across all datasets, streams, adapters and backbones. We set $\alpha=0.01$ and use $t_0=50$ to control the damping of the estimate during the initial observations. We set $\rho_{\max}=0.98$ and a lower bound of $10^{-6}$ on $\bar s_t-\bar b_t$ as numerical safeguards.

\subsection{Results} \label{sec:results}

\begin{figure*}
\centering
\includegraphics[width=0.75\linewidth]{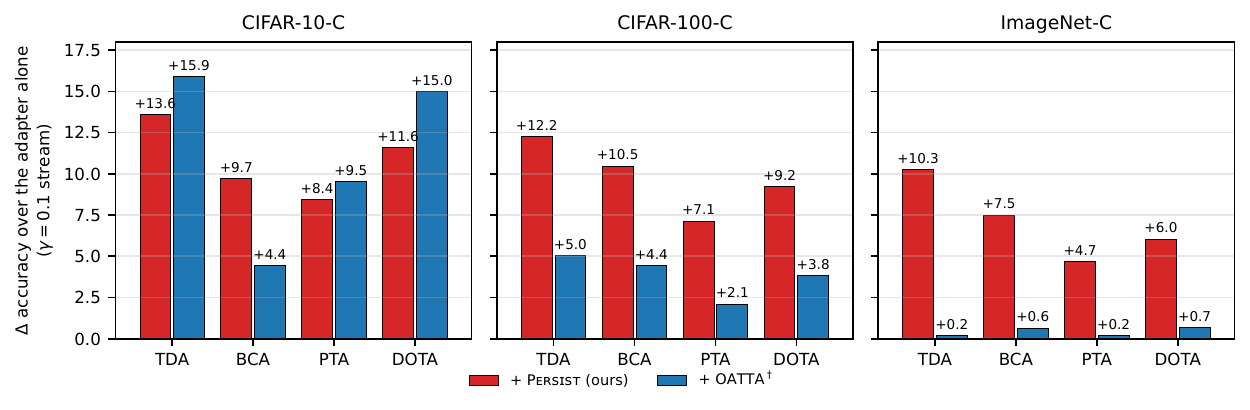}
\caption{\textsc{Persist} and OATTA$^\dagger$ on the TTA adapters on the three corruption suites. Dirichlet $\gamma=0.1$ stream, severity 5. Bars: mean $\Delta$ accuracy vs. base adapter over 15 corruptions and 3 seeds}
\label{fig:adapters_corruptions}
\end{figure*}

\Cref{tab:t1,tab:t2} report CLIP-ZS with each filter on the ten cross-domain datasets and the four ImageNet shifts, and \cref{fig:zs_corruptions} on the three corruption suites. \Cref{tab:t3} and \cref{fig:adapters_corruptions} report the four adapters with and without a filter on the Dirichlet stream with $\gamma=0.1$. The measured stay probability of every stream is given in italics, and the variation across seeds is reported in \cref{tab:supp_seeds} in the supplement.

\begin{table}[t]
\footnotesize\setlength{\tabcolsep}{2.5pt}
\centering
\caption{Comparison of \textsc{Persist} vs other filters on CLIP-ZS for the ImageNet variants. Accuracy and change relative to CLIP-ZS (i.i.d. block: change only), mean of three seeds. \dgain{Green}: gain of at least $0.5$ points; \dloss{red}: loss of more than $0.3$ points. \textbf{Bold}: best per stream and dataset. $^\dagger$: re-implemented}\label{tab:t2}
\resizebox{\linewidth}{!}{%
\begin{tabular}{lrrrrG}
\toprule
Method & IN-A & IN-V2 & IN-R & IN-S & Avg \\
\midrule
CLIP-ZS & 50.9 & 62.3 & 77.7 & 48.2 & 59.8 \\
\midrule
\textit{i.i.d.} & {\scriptsize\textit{0.01}} & {\scriptsize\textit{0.00}} & {\scriptsize\textit{0.01}} & {\scriptsize\textit{0.00}} & {\scriptsize\textit{0.00}} \\

\quad + EMA0.9 & \dloss{-23.6} & \dloss{-25.0} & \dloss{-31.1} & \dloss{-21.3} & \dloss{-25.2} \\
\quad + OATTA$^\dagger$ & \dzero{+0.0} & \dzero{-0.1} & \dzero{+0.0} & \dzero{+0.0} & \dzero{+0.0} \\
\quad + LAME & \dloss{-0.6} & \dloss{-0.3} & \dloss{-0.5} & \dloss{-0.4} & \dloss{-0.5} \\
\rowcolor{persistbg}\quad + \textsc{Persist} (ours) & \dzero{+0.0} & \dzero{+0.0} & \dzero{+0.0} & \dzero{+0.0} & \dzero{+0.0} \\
\midrule
\textit{Dirichlet  $\gamma=$1} & {\scriptsize\textit{0.17}} & {\scriptsize\textit{0.00}} & {\scriptsize\textit{0.54}} & {\scriptsize\textit{0.14}} & {\scriptsize\textit{0.21}} \\

\quad + EMA0.9 & 26.7\,\dloss{-24.2} & 37.4\,\dloss{-24.9} & 36.2\,\dloss{-41.4} & 25.7\,\dloss{-22.6} & 31.5\,\dloss{-28.3} \\
\quad + OATTA$^\dagger$ & 51.3\,\dzero{+0.4} & 62.3\,\dzero{-0.1} & 80.5\,\dgain{+2.8} & 48.3\,\dzero{+0.1} & 60.6\,\dgain{+0.8} \\
\quad + LAME & 49.8\,\dloss{-1.1} & 61.8\,\dloss{-0.5} & 78.6\,\dgain{+0.9} & 48.1\,\dzero{-0.1} & 59.6\,\dzero{-0.2} \\
\rowcolor{persistbg}\quad + \textsc{Persist} (ours) & \textbf{52.9}\,\dgain{+2.0} & \textbf{62.3}\,\dzero{+0.0} & \textbf{85.0}\,\dgain{+7.3} & \textbf{49.5}\,\dgain{+1.3} & \textbf{62.4}\,\dgain{+2.7} \\
\midrule
\textit{Dirichlet  $\gamma=$0.1} & {\scriptsize\textit{0.57}} & {\scriptsize\textit{0.14}} & {\scriptsize\textit{0.82}} & {\scriptsize\textit{0.60}} & {\scriptsize\textit{0.53}} \\

\quad + EMA0.9 & 37.0\,\dloss{-14.0} & 32.5\,\dloss{-29.8} & 60.3\,\dloss{-17.4} & 31.4\,\dloss{-16.8} & 40.3\,\dloss{-19.5} \\
\quad + OATTA$^\dagger$ & 56.0\,\dgain{+5.0} & 62.6\,\dzero{+0.3} & 86.0\,\dgain{+8.3} & 48.7\,\dzero{+0.5} & 63.3\,\dgain{+3.5} \\
\quad + LAME & 53.9\,\dgain{+3.0} & 62.4\,\dzero{+0.0} & 84.3\,\dgain{+6.6} & 51.4\,\dgain{+3.2} & 63.0\,\dgain{+3.2} \\
\rowcolor{persistbg}\quad + \textsc{Persist} (ours) & \textbf{63.7}\,\dgain{+12.8} & \textbf{64.0}\,\dgain{+1.7} & \textbf{92.3}\,\dgain{+14.6} & \textbf{58.6}\,\dgain{+10.4} & \textbf{69.6}\,\dgain{+9.9} \\
\midrule
\textit{Dirichlet  $\gamma=$0.01} & {\scriptsize\textit{0.87}} & {\scriptsize\textit{0.63}} & {\scriptsize\textit{0.96}} & {\scriptsize\textit{0.89}} & {\scriptsize\textit{0.84}} \\
\quad + EMA0.9 & 64.0\,\dgain{+13.1} & 36.9\,\dloss{-25.4} & 85.8\,\dgain{+8.1} & 53.5\,\dgain{+5.3} & 60.1\,\dzero{+0.3} \\
\quad + OATTA$^\dagger$ & 59.5\,\dgain{+8.6} & 64.7\,\dgain{+2.4} & 87.0\,\dgain{+9.3} & 49.0\,\dgain{+0.8} & 65.1\,\dgain{+5.3} \\
\quad + LAME & 64.3\,\dgain{+13.4} & 67.1\,\dgain{+4.8} & 91.2\,\dgain{+13.5} & 58.0\,\dgain{+9.8} & 70.2\,\dgain{+10.4} \\

\rowcolor{persistbg}\quad + \textsc{Persist} (ours) & \textbf{76.7}\,\dgain{+25.8} & \textbf{75.8}\,\dgain{+13.5} & \textbf{96.6}\,\dgain{+18.9} & \textbf{68.3}\,\dgain{+20.1} & \textbf{79.3}\,\dgain{+19.6} \\
\bottomrule
\end{tabular} }
\end{table}

\textbf{Performance on i.i.d.\ streams}
On i.i.d.\ streams, \textsc{Persist} changes the accuracy of CLIP-ZS by at most $0.1$ points on all the datasets in \cref{tab:t1,tab:t2} and the three corruption suites (\cref{fig:zs_corruptions}). The other filters do not and OATTA$^\dagger$ loses $3.7$ points on EuroSAT, LAME $2.5$ points on average over the cross-domain datasets, and EMA0.9 $33.8$ and $25.2$ points on average across the cross-domain datasets and the ImageNet shifts, respectively. EMA0.9 smooths the outputs with a fixed weight without estimating persistence, and making it worse when there is no persistence to exploit.

\begin{table*}[t]
\footnotesize\setlength{\tabcolsep}{2.5pt}
\centering
\caption{Comparison of \textsc{Persist} and OATTA$^\dagger$ on the four TTA adapters on the Dirichlet stream with $\gamma=0.1$. Accuracy of each adapter, with each filter, and the change relative to the adapter, avg of three seeds; \textbf{Bold}: best $^\dagger$: re-implemented.}
\label{tab:t3}
\resizebox{\linewidth}{!}{%
\begin{tabular}{lrrrrrrrrrrrrr}
\toprule
Dataset & \textit{stay} & \multicolumn{3}{c}{TDA} & \multicolumn{3}{c}{BCA} & \multicolumn{3}{c}{PTA} & \multicolumn{3}{c}{DOTA} \\
\cmidrule(lr){3-5} \cmidrule(lr){6-8} \cmidrule(lr){9-11} \cmidrule(lr){12-14}
 & & no filter & + \textsc{Persist} & + OATTA$^\dagger$ & no filter & + \textsc{Persist} & + OATTA$^\dagger$ & no filter & + \textsc{Persist} & + OATTA$^\dagger$ & no filter & + \textsc{Persist} & + OATTA$^\dagger$ \\
\midrule
IN-A & {\scriptsize\textit{0.57}} & 51.4 & \textbf{62.8}\,\dgain{+11.4} & 55.5\,\dgain{+4.2} & 50.8 & \textbf{64.1}\,\dgain{+13.3} & 57.6\,\dgain{+6.8} & 51.0 & \textbf{56.2}\,\dgain{+5.2} & 53.1\,\dgain{+2.1} & 52.7 & \textbf{60.0}\,\dgain{+7.3} & 57.1\,\dgain{+4.4} \\
IN-V2 & {\scriptsize\textit{0.14}} & 62.7 & \textbf{64.2}\,\dgain{+1.6} & 62.9\,\dzero{+0.2} & 62.2 & \textbf{63.9}\,\dgain{+1.7} & 62.6\,\dzero{+0.4} & 62.9 & \textbf{63.5}\,\dgain{+0.6} & 62.9\,\dzero{+0.0} & 62.9 & \textbf{64.3}\,\dgain{+1.5} & 63.1\,\dzero{+0.3} \\
IN-R & {\scriptsize\textit{0.82}} & 78.0 & \textbf{92.6}\,\dgain{+14.6} & 86.2\,\dgain{+8.2} & 77.4 & \textbf{91.5}\,\dgain{+14.0} & 78.7\,\dgain{+1.3} & 76.7 & \textbf{85.6}\,\dgain{+8.9} & 81.1\,\dgain{+4.4} & 78.7 & \textbf{89.7}\,\dgain{+11.0} & 84.8\,\dgain{+6.1} \\
IN-S & {\scriptsize\textit{0.60}} & 50.0 & \textbf{61.0}\,\dgain{+10.9} & 50.3\,\dzero{+0.2} & 48.6 & \textbf{58.9}\,\dgain{+10.3} & 49.1\,\dgain{+0.6} & 50.1 & \textbf{56.2}\,\dgain{+6.1} & 51.4\,\dgain{+1.3} & 51.3 & \textbf{55.4}\,\dgain{+4.1} & 52.4\,\dgain{+1.0} \\
\rowcolor{gray!15} \textit{Avg} & & 60.5 & \textbf{70.1}\,\dgain{+9.6} & 63.7\,\dgain{+3.2} & 59.8 & \textbf{69.6}\,\dgain{+9.8} & 62.0\,\dgain{+2.2} & 60.1 & \textbf{65.4}\,\dgain{+5.2} & 62.1\,\dgain{+2.0} & 61.4 & \textbf{67.4}\,\dgain{+6.0} & 64.4\,\dgain{+3.0} \\
\midrule
Aircraft & {\scriptsize\textit{0.49}} & 25.4 & \textbf{27.2}\,\dgain{+1.8} & 25.8\,\dzero{+0.5} & 24.8 & \textbf{26.9}\,\dgain{+2.1} & 17.1\,\dloss{-7.7} & 25.6 & \textbf{27.4}\,\dgain{+1.8} & 26.2\,\dgain{+0.7} & 26.4 & \textbf{28.1}\,\dgain{+1.7} & 26.5\,\dzero{+0.1} \\
Caltech & {\scriptsize\textit{0.48}} & 94.0 & \textbf{94.8}\,\dgain{+0.8} & 94.3\,\dzero{+0.3} & 93.7 & \textbf{94.2}\,\dzero{+0.5} & 93.9\,\dzero{+0.1} & 94.2 & \textbf{94.9}\,\dgain{+0.6} & 94.6\,\dzero{+0.4} & 94.0 & \textbf{95.0}\,\dgain{+1.0} & 94.4\,\dzero{+0.4} \\
Cars & {\scriptsize\textit{0.56}} & 67.2 & \textbf{73.2}\,\dgain{+5.9} & 69.8\,\dgain{+2.5} & 66.6 & \textbf{71.9}\,\dgain{+5.3} & 69.0\,\dgain{+2.4} & 68.8 & \textbf{74.0}\,\dgain{+5.1} & 70.7\,\dgain{+1.8} & 70.1 & \textbf{75.8}\,\dgain{+5.7} & 72.8\,\dgain{+2.8} \\
DTD & {\scriptsize\textit{0.69}} & 45.7 & \textbf{52.3}\,\dgain{+6.6} & 50.1\,\dgain{+4.4} & 44.2 & \textbf{51.0}\,\dgain{+6.8} & 40.3\,\dloss{-3.9} & 47.7 & \textbf{50.8}\,\dgain{+3.2} & 49.6\,\dgain{+1.9} & 47.4 & \textbf{53.3}\,\dgain{+5.9} & 51.1\,\dgain{+3.6} \\
EuroSAT & {\scriptsize\textit{0.99}} & 58.6 & \textbf{66.5}\,\dgain{+7.9} & 65.8\,\dgain{+7.2} & 39.4 & \textbf{44.3}\,\dgain{+5.0} & 42.1\,\dgain{+2.7} & 47.1 & \textbf{51.7}\,\dgain{+4.6} & 51.2\,\dgain{+4.1} & 58.1 & 62.3\,\dgain{+4.2} & \textbf{62.4}\,\dgain{+4.3} \\
Flowers & {\scriptsize\textit{0.43}} & 71.4 & \textbf{72.9}\,\dgain{+1.5} & 72.3\,\dgain{+0.9} & 70.7 & \textbf{71.4}\,\dgain{+0.7} & 61.8\,\dloss{-8.8} & 74.6 & \textbf{76.2}\,\dgain{+1.5} & 75.4\,\dgain{+0.8} & 74.8 & \textbf{76.3}\,\dgain{+1.5} & 74.5\,\dzero{-0.3} \\
Food & {\scriptsize\textit{0.89}} & 86.2 & \textbf{96.7}\,\dgain{+10.5} & 93.6\,\dgain{+7.4} & 85.8 & \textbf{96.3}\,\dgain{+10.5} & 92.1\,\dgain{+6.4} & 85.8 & \textbf{93.1}\,\dgain{+7.3} & 90.4\,\dgain{+4.6} & 86.9 & \textbf{95.6}\,\dgain{+8.8} & 92.9\,\dgain{+6.0} \\
Pets & {\scriptsize\textit{0.88}} & 89.6 & \textbf{96.5}\,\dgain{+6.9} & 93.9\,\dgain{+4.3} & 88.6 & \textbf{95.1}\,\dgain{+6.5} & 91.6\,\dgain{+3.0} & 90.2 & \textbf{95.7}\,\dgain{+5.5} & 94.0\,\dgain{+3.9} & 91.5 & \textbf{97.0}\,\dgain{+5.5} & 95.3\,\dgain{+3.8} \\
SUN & {\scriptsize\textit{0.60}} & 67.6 & \textbf{77.0}\,\dgain{+9.3} & 70.0\,\dgain{+2.3} & 66.4 & \textbf{76.0}\,\dgain{+9.6} & 67.6\,\dgain{+1.2} & 68.8 & \textbf{74.1}\,\dgain{+5.3} & 70.5\,\dgain{+1.7} & 69.7 & \textbf{76.9}\,\dgain{+7.2} & 72.4\,\dgain{+2.7} \\
UCF & {\scriptsize\textit{0.53}} & 70.6 & \textbf{74.0}\,\dgain{+3.5} & 72.3\,\dgain{+1.7} & 67.8 & \textbf{69.6}\,\dgain{+1.8} & 66.7\,\dloss{-1.1} & 72.7 & \textbf{74.7}\,\dgain{+2.0} & 73.5\,\dgain{+0.8} & 72.7 & \textbf{74.8}\,\dgain{+2.1} & 73.5\,\dgain{+0.9} \\
\rowcolor{gray!15} \textit{Avg} & & 67.6 & \textbf{73.1}\,\dgain{+5.5} & 70.8\,\dgain{+3.1} & 64.8 & \textbf{69.7}\,\dgain{+4.9} & 64.2\,\dloss{-0.6} & 67.6 & \textbf{71.3}\,\dgain{+3.7} & 69.6\,\dgain{+2.1} & 69.2 & \textbf{73.5}\,\dgain{+4.4} & 71.6\,\dgain{+2.4} \\
\bottomrule
\end{tabular} }
\end{table*}

\textbf{Performance under label persistence}
The benefit of \textsc{Persist} increases with the label persistence of the stream. As $\gamma$ decreases from $1$ to $0.1$ and $0.01$, the average gain rises from $+2.2$ to $+5.4$ and $+9.6$ points on the cross-domain datasets, and from $+2.7$ to $+9.9$ and $+19.6$ points on the ImageNet shifts. On the corruption suites at $\gamma=0.01$, \textsc{Persist} gains $+13.4$, $+17.3$ and $+17.7$ points on CIFAR-10-C, CIFAR-100-C and ImageNet-C, respectively (\cref{fig:zs_corruptions}).

This gain also depends on the persistence that is actually observed within each dataset. For $\gamma=0.1$, \textsc{Persist} improves ImageNet-V2 by only $+1.7$ points (stay probability $0.14$), but ImageNet-R by $+14.6$ points (stay probability $0.82$). When the stay probability is zero, as for ImageNet-V2 at $\gamma=1$, \textsc{Persist} leaves accuracy unchanged, consistent with its behaviour on i.i.d.\ streams. EuroSAT and CIFAR-10-C are the exceptions, as they have only ten classes and their Dirichlet streams are nearly class-sorted (stay probability $0.99$--$1.00$). EMA0.9 gives the best results on these streams and on CIFAR-100-C at $\gamma=0.01$, but loses $26.0$ and $36.3$ points on their i.i.d.\ streams, showing the risk of smoothing with a fixed weight without estimating the persistence of the stream.

\textbf{Performance with other TTA adapters}
As presented in Table~\ref{tab:t3}, on  $\gamma=0.1$ stream, \textsc{Persist} improves every adapter on every dataset, with gains ranging from $0.5$ to $14.6$ points. It outperforms OATTA$^\dagger$ on $55$ of the $56$ adapter and dataset pairs. The average ImageNet shift improvements are $9.6$, $9.8$, $5.2$ and $6.0$ points for TDA, BCA, PTA and DOTA, respectively. On i.i.d.\ streams, \textsc{Persist} changes1 the accuracy of any adapter by at most $0.1$ points, whereas OATTA$^\dagger$ loses up to $2.2$ points on the cross-domain datasets and $6.8$ points on CIFAR-100-C (\cref{sec:additional-res} in the supplement).

\textbf{One scalar versus a full transition matrix}
The advantage of a single persistence parameter over the full transition matrix of OATTA$^\dagger$ increases with the number of classes. On the corruption suites (\cref{fig:adapters_corruptions}), OATTA$^\dagger$ is ahead on CIFAR-10-C (10 classes) for three of the four adapters, whereas \textsc{Persist} is ahead for all four adapters on CIFAR-100-C (100 classes). The difference is largest on ImageNet-C (1000 classes), where \textsc{Persist} improves the adapters by $4.7$ to $10.3$ points, against at most $0.7$ points for OATTA$^\dagger$. 
\begin{table}[t]
\footnotesize\setlength{\tabcolsep}{2.5pt}
\centering
\caption{Results on other backbones. Zero-shot accuracy of RN50 and SigLIP-B/16 and the change with \textsc{Persist} on i.i.d. and Dirichlet~0.1 streams. Avg over 3 seeds, CIFAR-100-C over the 15 corruptions at severity 5.}
\label{tab:backbone}
\resizebox{\linewidth}{!}{%
\begin{tabular}{lrrrrG}
\toprule
Backbone & IN-A & DTD & EuroSAT & C100-C & Avg \\
\midrule
RN50 ZS & 23.7 & 43.0 & 36.2 & 15.2 & 29.5 \\
\quad + \method, i.i.d. & \dzero{+0.0} & \dzero{+0.0} & \dzero{-0.2} & \dzero{-0.1} & \dzero{-0.1} \\
\quad + \method, $\gamma=$\ 0.1 & \dgain{+6.4} & \dgain{+6.8} & \dgain{+8.7} & \dgain{+3.0} & \dgain{+6.2} \\
\midrule
SigLIP-B/16 ZS & 45.3 & 62.1 & 44.2 & 35.7 & 46.8 \\
\quad + \method, i.i.d. & \dzero{+0.0} & \dzero{+0.0} & \dzero{-0.1} & \dzero{-0.1} & \dzero{+0.0} \\
\quad + \method, $\gamma=$\ 0.1 & \dgain{+10.4} & \dgain{+7.9} & \dgain{+9.5} & \dgain{+9.0} & \dgain{+9.2} \\
\bottomrule
\end{tabular}
 }
\end{table}

\textbf{Performance with other backbones}
We further evaluate whether the behaviour transfers beyond ViT-B/16 on CLIP-ZS with two other encoders: CLIP with ResNet-50 (RN50) backbone and SigLIP-B/16. We use the hyperparameters selected for ViT-B/16. As shown in \cref{tab:backbone}, on i.i.d. streams, \textsc{Persist} has negligible impact across both backbones (at most $-0.2$ points). On Dirichlet streams with $\gamma=0.1$, it improves accuracy by $6.2$ points on average with RN50 and $9.2$ with SigLIP, compared to the $9.5$ with ViT-B/16 on the same four datasets. The smallest improvement is observed on CIFAR-100-C with RN50 ($+3.0$ points), which also has the lowest zero-shot accuracy ($15.2\%$) among these datasets.

\textbf{Computational cost}
\textsc{Persist} adds a negligible cost to the base model. A full transition matrix requires $O(C^2)$ operations per image, but with $\mathbf{A}_\rho$ (\cref{eq:Arho}) the prior reduces to \cref{eq:filter} and the filtering and estimation step take $O(C)$. On an NVIDIA A40 GPU, estimating $\hat\rho_t$ adds on average $4\,\mu$s per image at $C=100$ and $19\,\mu$s at $C=1000$ over filtering with a fixed $\rho$, measured as the wall-clock time of the streaming loop without feature extraction. OATTA$^\dagger$ adds about $0.6$\,ms and LAME about $0.9$\,ms.

\begin{table*}[t]
\footnotesize\setlength{\tabcolsep}{2.5pt}
\centering
\caption{Ablation of \textsc{Persist} on CLIP-ZS (avg 3 seeds). i.i.d.: change in accuracy over CLIP-ZS; Dirichlet ($\gamma=0.1$): accuracy and change. C100-C: CIFAR-100-C, mean over 15 corruptions.}
\label{tab:ablation}
\resizebox{\linewidth}{!}{%
\begin{tabular}{cccrrrrGrrrrG}
\toprule
$\bar b_t$ & $\bar s_t$& $\hat\rho_t$ & \multicolumn{5}{c}{i.i.d.} & \multicolumn{5}{c}{Dirichlet $\gamma=0.1$} \\
\cmidrule(lr){4-8} \cmidrule(lr){9-13}
 & & & IN-A & DTD & EuroSAT & C100-C & Avg & IN-A & DTD & EuroSAT & C100-C & Avg \\
\midrule
\multicolumn{3}{l}{CLIP-ZS} & 50.9 & 44.0 & 48.4 & 36.1 & 44.9 & 50.9 & 44.0 & 48.4 & 36.1 & 44.9 \\
\midrule
\rowcolor{persistbg}\cmark & \cmark & \cmark & \dzero{+0.0} & \dzero{+0.0} & \dzero{-0.1} & \dzero{-0.1} & \dzero{-0.1} & 63.7\,\dgain{+12.8} & 50.8\,\dgain{+6.8} & 56.6\,\dgain{+8.2} & 46.2\,\dgain{+10.1} & 54.3\,\dgain{+9.5} \\
\xmark & \cmark & \cmark & \dzero{-0.1} & \dzero{-0.1} & \dloss{-3.4} & \dloss{-1.3} & \dloss{-1.2} & 63.8\,\dgain{+12.9} & 50.8\,\dgain{+6.7} & 57.7\,\dgain{+9.3} & 46.1\,\dgain{+10.0} & 54.6\,\dgain{+9.7} \\
\cmark & \xmark & \cmark & \dzero{+0.0} & \dzero{+0.0} & \dzero{+0.0} & \dzero{+0.0} & \dzero{+0.0} & 61.4\,\dgain{+10.5} & 49.0\,\dgain{+5.0} & 52.2\,\dgain{+3.8} & 42.3\,\dgain{+6.2} & 51.2\,\dgain{+6.4} \\
-- & -- & 0.9 & \dloss{-10.8} & \dloss{-18.7} & \dloss{-17.5} & \dloss{-22.0} & \dloss{-17.2} & 63.6\,\dgain{+12.7} & 46.4\,\dgain{+2.3} & 59.6\,\dgain{+11.3} & 40.9\,\dgain{+4.8} & 52.6\,\dgain{+7.8} \\
--& -- & ML-$\rho$ & \dzero{-0.1} & \dzero{+0.0} & \dzero{-0.3} & \dloss{-5.7} & \dloss{-1.5} & 65.4\,\dgain{+14.5} & 49.0\,\dgain{+5.0} & 59.6\,\dgain{+11.2} & 41.3\,\dgain{+5.2} & 53.8\,\dgain{+9.0} \\
\bottomrule
\end{tabular} }
\end{table*}

\subsection{Ablation Study}\label{sec:ablation}
Table~\ref{tab:ablation} ablates each component of \textsc{Persist} across four representative datasets. Removing $\bar a_t$ removes the persistence estimate, and \textsc{Persist} reduces to CLIP-ZS (first row). The chance term $\bar b_t$ separates persistence from agreement by chance. For example,  EuroSAT has only ten classes and consecutive labels agree $10\%$ of the time even on an i.i.d.\ stream. Without $\bar b_t$, the estimate counts this agreement as persistence, and i.i.d.\ accuracy drops by $3.4$ points, while the average Dirichlet gain remains comparable ($+9.7$ vs.\ $+9.5$). Conversely, removing the self-agreement normalisation $\bar s_t$ preserves i.i.d.\ accuracy, but underestimates persistence and drops the average Dirichlet gain from $+9.5$ to $+6.4$.

Fixing $\rho=0.9$ loses $17.2$ points on i.i.d.\ streams. ML-$\rho$ selects $\rho$ online from $20$ grid values in $[0,0.95]$ by scoring each candidate's predictive likelihood under its own filter. It yields the largest gain on ImageNet-A ($+14.5$), but loses $5.7$ points on the i.i.d.\ stream of CIFAR-100-C, almost entirely on the five corruptions on which CLIP-ZS is correct on less than $28\%$ of the images. Only \textsc{Persist} stays within $0.1$ points of CLIP-ZS on every i.i.d.\ stream while remaining within $0.2$ points of the highest average Dirichlet gain.

\section{Conclusion} \label{sec:conclusion}
Existing streaming TTA of VLMs typically treats the labels of consecutive samples in a batch-one stream as independent. We showed that exploiting label persistence can improve streaming prediction without compromising performance on i.i.d.\ streams. To this end, we proposed \textsc{Persist}, a lightweight Bayesian filter that models label persistence with a single scalar. It estimates this scalar online from the posteriors of the frozen model, the resulting filter in closed form, either directly to the model's posterior or to that of an existing TTA adapter. Across the natural-shift and corruption benchmarks, \textsc{Persist} improves performance on persistent streams and is comparable on i.i.d.\ streams. It also provides a more scalable alternative to full transition-matrix estimation, particularly as the number of classes increases. An interesting direction is to extend label persistence beyond classification to detection and segmentation, where images contain multiple labels and transitions no longer operate over a single class.

\textbf{Limitations} Our evaluation uses Dirichlet-ordered test sets and does not cover streams with near-duplicate images, missing samples or drifting class frequencies, or periodic or structured class transitions.

{
    \small
    \bibliographystyle{ieeenat_fullname}
    \bibliography{main}
}

\clearpage
\setcounter{page}{1}
\maketitlesupplementary

\section{LLM Usage Statement}
The authors used ChatGPT (OpenAI) and Claude (Anthropic) as tools during the preparation of this work. The research ideas, methods, hypotheses, and experimental protocols were developed by the authors. The tools were used as follows. Writing and related work: editing and restructuring author written content for language, clarity and consistency, and providing feedback. Code and experiments: generating parts of the implementation and the scripts to run and log the experiments over multiple seeds and settings, and the scripts to plot figures from the logged results and produce the final result tables. All generated code was reviewed, tested and verified by the authors. The interpretation of results remained the responsibility of the authors. The authors take full responsibility for all submitted content.

\section{Methodology: Extended} \label{sec:supple_persist}

\Cref{alg:persist} summarises our method \textsc{Persist} over an online stream. \textsc{Persist} uses the posterior prediction $\mathbf q_t$ of the TTA adapter along with the zero-shot posterior prediction $\mathbf q^0_t$, computed from the same feature in the forward pass. Each step additionally needs three inner products, one running mean update and one element-wise product, each with a cost of $O(C)$. Unlike OATTA~\cite{oatta}, there are no $C\times C$ matrix operations. For the zero-shot model, $g$ simply returns $\mathbf q_t=\mathbf q^0_t$ and has no internal state.

\begin{algorithm}[t]
\caption{\textsc{Persist} on a stream. Only $\mathbf p_{t-1}$, $\mathbf q^0_{t-1}$, $\bar{\mathbf q}_t$ and $\bar a_t,\bar b_t,\bar s_t$ are stored between steps.}
\label{alg:persist}
\begin{algorithmic}[1]
\Require Adapter $g$ with initial state $\mathcal M_0$;

         constants $\alpha$, $t_0$, $\rho_{\max}$
\State $\mathbf p_0 \gets \frac{1}{C}\mathbf 1$;
       $\hat\rho_1 \gets 0$; $\bar{\mathbf q}_1 \gets \mathbf 0$;\quad $\bar a_1,\bar b_1,\bar s_1 \gets 0$
\For{each incoming $x_t$, $t=1,\ldots,T$}

    \State $\mathbf f_t \gets \operatorname{ImageEncoder}(x_t)$
    \State \textit{// Obtain the zero-shot and adapter predictions}
    \State $\mathbf q^0_t \gets
       \operatorname{softmax}(\tau\mathbf W\mathbf f_t)$
       \Comment{\cref{eq:zeroshot}}
    \State $(\mathbf q_t,\mathcal M_t)
       \gets g(\mathbf f_t,\mathcal M_{t-1})$
       \Comment{Unchanged adapter}

    \If{$t\geq 2$}
        \State \textit{// Estimate persistence}
        \State $m_t \gets \max\{1/(t-1),\alpha\}$
        \State $\bar a_t \gets (1-m_t)\bar a_{t-1}
          +m_t\langle\mathbf q^0_{t-1},\mathbf q^0_t\rangle$
        \State $\bar b_t \gets (1-m_t)\bar b_{t-1}
          +m_t\langle\bar{\mathbf q}_t,\mathbf q^0_t\rangle$
        \State $\bar s_t \gets (1-m_t)\bar s_{t-1}
          +m_t\|\mathbf q^0_t\|^2$
\State $\hat\rho_t \gets
          \left(\frac{\bar a_t-\bar b_t}{\bar s_t-\bar b_t}\right)
          \frac{t-1}{t-1+t_0}$
          \Comment{\cref{eq:rhohat}}
    \EndIf

    \State \textit{// Update the running mean}
    \State $\bar{\mathbf q}_{t+1} \gets
       \bar{\mathbf q}_t+
       \frac{\mathbf q^0_t-\bar{\mathbf q}_t}{t}$

    \State \textit{// Filter the prediction with \textsc{Persist}}
    \State $\boldsymbol\pi_t \gets
       \hat\rho_t\mathbf p_{t-1}
       +\frac{1-\hat\rho_t}{C}\mathbf 1$
       \Comment{\cref{eq:filter}}
    \State $\mathbf p_t \gets
       \frac{\boldsymbol\pi_t\odot\mathbf q_t}
       {\mathbf 1^\top(\boldsymbol\pi_t\odot\mathbf q_t)}$
       \Comment{\cref{eq:update}}

    \State \textbf{Output:} $\hat y_t \gets
       \arg\max_c p_t(c)$

\EndFor
\end{algorithmic}
\end{algorithm}

As in the main text, the term $\bar s_t-\bar b_t$ is bounded below by $10^{-6}$, and the ratio is clipped to $[0,\rho_{\max}]$, with $\rho_{\max} = 0.98$.

\textbf{Stationary distribution and stay probability} For any probability vector $\boldsymbol\mu$, 
\begin{equation*}
   \boldsymbol\mu^\top\mathbf A_{\rho,\boldsymbol\mu}=\rho\,\boldsymbol\mu^\top+(1-\rho)\,(\boldsymbol\mu^\top\mathbf 1)\,\boldsymbol\mu^\top=\boldsymbol\mu^\top
\end{equation*}
so $\boldsymbol\mu$ is the stationary distribution of the chain in \cref{eq:Amu}. If $y_{t-1}\sim\boldsymbol\mu$, the stay probability, i.e.\ the probability that two consecutive labels agree, is 
\begin{equation*}
P(y_t=y_{t-1})=\sum_{c=1}^C\mu_c\big(\rho+(1-\rho)\mu_c\big)=\rho+(1-\rho)\|\boldsymbol\mu\|^2,
\end{equation*}
which gives \cref{eq:identity} after solving for $\rho$.

\textbf{Interpretation} Consider the ideal case where the zero-shot posterior predictions are the one-hot true labels, $\mathbf q^0_t=\mathbf e_{y_t}$. Although this is not observed, it illustrates what each term of our estimator measures: $a_t$ equals $1$ if consecutive labels agree and $0$ otherwise, $b_t$ is the empirical frequency of $y_t$ among the previous labels, and $s_t=1$. Their running averages thus estimate the stay probability, the chance agreement $\|\boldsymbol\mu\|^2$ and $1$, respectively, which are the three terms of \cref{eq:identity}. Hence the ratio in \cref{eq:rhohat} estimates $\rho$, up to the shrinkage of early estimates, the clipping and finite-sample error. As we use the soft posteriors of the predictions in practice, the three terms measure agreement of the predictions rather than that of the labels, and our estimate is an approximation of $\rho$. 

\subsection{The ML-$\rho$ variant}\label{sec:supp_ml}
The ablation in \cref{tab:ablation} compares the agreement estimator of \textsc{Persist} with a variant that selects the persistence by predictive likelihood, denoted by ML-$\rho$. ML-$\rho$ keeps a grid of candidate values for $\rho$, scores each candidate online by how well it predicts the stream so far, and uses the best-scoring candidate at each step. Both the variants use the same filter from \cref{eq:filter,eq:update}, and differ only in how $\hat\rho_t$ is set at each step $t$.

\textbf{Predictive likelihood of a persistence value} For a candidate value of $\rho$, we predict the current label by mixing the previous filtered posterior with the stream average, $\boldsymbol\pi_t(\rho)=\rho\,\mathbf p_{t-1}+(1-\rho)\,\bar{\mathbf q}_t$, in the same way as the filter in \cref{eq:filter}. The predictive likelihood measures how well this prediction agrees with the current posterior,
\begin{equation}
\mathcal L_t(\rho)=\boldsymbol\pi_t(\rho)^{\top}\mathbf q_t=\rho\,\mathbf p_{t-1}^{\top}\mathbf q_t+(1-\rho)\,\bar{\mathbf q}_t^{\top}\mathbf q_t,
\label{eq:ml_lik}
\end{equation}
where $\mathbf p_{t-1}$ is the previous filtered posterior, $\mathbf q_t$ is the current posterior of the base model, and $\bar{\mathbf q}_t$ is the running mean of its previous posteriors $\mathbf q_1,\dots,\mathbf q_{t-1}$. Therefore, a value $\rho>0$ is favoured only when the previous posterior predicts the current one better than the stream average, rather than merely reflecting a skewed class distribution.

\textbf{Selecting $\hat\rho_t$} At every step, we compare each candidate with the no persistence value $\rho=0$, and average this over time to obtain its score $\mathcal S_t(\rho)$,
\begin{gather}
\mathcal R_t(\rho)
=
\log\mathcal L_t(\rho)-\log\mathcal L_t(0),\\
\mathcal S_t(\rho)
=
(1-m_t)\mathcal S_{t-1}(\rho)+m_t\mathcal R_t(\rho),
\label{eq:ml_score}
\end{gather}
where $\mathcal R_t(\rho)$ is the log-likelihood ratio of $\rho$ against $\rho=0$ at step $t$, and the score $\mathcal S_t(\rho)$, initialised to $0$, is its running average with the same $m_t=\max\{1/(t-1),\alpha\}$ and $\alpha=0.01$ as \textsc{Persist}. A candidate therefore scores above zero only if it has predicted the stream better than the no persistence value. We take the candidate with the highest score and as in \textsc{Persist},
\begin{equation}
\hat\rho_t
=
\frac{t-1}{t-1+t_0}
\arg\max_{\rho\in\mathcal G}\mathcal S_t(\rho),
\label{eq:ml_rho}
\end{equation}
with $t_0=50$. We update the scores with $\mathbf q_t$ before selecting $\hat\rho_t$, and then filter with $\hat\rho_t$ as in \cref{eq:filter,eq:update}.

\section{Additional Experimental Setup Details}

\textbf{Datasets}
\Cref{tab:supp_datasets} lists the number of classes and test images of every dataset, and the stay probability of every stream used in the main paper. The i.i.d.\ stream is a random permutation of the test set.
\begin{table}[t]
\footnotesize\setlength{\tabcolsep}{3pt}
\centering
\caption{Datasets and streams. $C$: number of classes. Images: test images per stream; for the corruption datasets, each of the fifteen corruptions is a separate stream of this size. Stay probability is the fraction of consecutive images with the same label, measured with the true labels, mean of three seeds.}
\label{tab:supp_datasets}
\begin{tabular}{lrrcccc}
\toprule
 & & & \multicolumn{4}{c}{Stay probability} \\ \cmidrule(lr){4-7}
Dataset & $C$ & Images & i.i.d. & $\gamma=1$ & $\gamma=0.1$ & $\gamma=0.01$ \\
\midrule
IN-A~\cite{imageneta} & 200 & 7{,}500 & 0.01 & 0.17 & 0.57 & 0.87 \\
IN-V2~\cite{imagenetv2} & 1000 & 10{,}000 & 0.00 & 0.00 & 0.14 & 0.63 \\
IN-R~\cite{imagenetr} & 200 & 30{,}000 & 0.01 & 0.54 & 0.82 & 0.96 \\
IN-S~\cite{imagenetsketch} & 1000 & 50{,}889 & 0.00 & 0.14 & 0.60 & 0.89 \\
\midrule
Aircraft & 100 & 3{,}333 & 0.01 & 0.05 & 0.49 & 0.85 \\
Caltech & 100 & 2{,}465 & 0.03 & 0.17 & 0.48 & 0.83 \\
Cars & 196 & 8{,}041 & 0.01 & 0.09 & 0.56 & 0.88 \\
DTD & 47 & 1{,}692 & 0.02 & 0.27 & 0.69 & 0.91 \\
EuroSAT & 10 & 8{,}100 & 0.10 & 0.99 & 0.99 & 1.00 \\
Flowers & 102 & 2{,}463 & 0.01 & 0.06 & 0.43 & 0.82 \\
Food & 101 & 30{,}300 & 0.01 & 0.72 & 0.89 & 0.98 \\
Pets & 37 & 3{,}669 & 0.03 & 0.69 & 0.88 & 0.96 \\
SUN & 397 & 19{,}850 & 0.00 & 0.13 & 0.60 & 0.89 \\
UCF & 101 & 3{,}783 & 0.01 & 0.07 & 0.53 & 0.87 \\
\midrule
CIFAR-10-C & 10 & 10{,}000 & 0.10 & 0.99 & 0.99 & 1.00 \\
CIFAR-100-C & 100 & 10{,}000 & 0.01 & 0.37 & 0.75 & 0.94 \\
ImageNet-C & 1000 & 50{,}000 & 0.00 & 0.13 & 0.60 & 0.89 \\
\bottomrule
\end{tabular}
\end{table}

\begin{table*}[t]
\footnotesize\setlength{\tabcolsep}{2.5pt}
\centering
\caption{Comparison of plugging in \textsc{Persist} and OATTA$^\dagger$ on the four TTA adapters on the Dirichlet stream with $\gamma=1$. Accuracy of each adapter alone and with each filter, and the change relative to the adapter, mean of three seeds; corruption suites: mean over the fifteen corruptions. \dgain{Green}: gain of at least $0.5$ points; \dloss{red}: loss of more than $0.3$ points. \textbf{Bold}: best. $^\dagger$: re-implemented.}
\label{tab:adapter_d1}
\resizebox{\linewidth}{!}{%
\begin{tabular}{lrrrrrrrrrrrrr}
\toprule
Dataset & \textit{stay} & \multicolumn{3}{c}{TDA} & \multicolumn{3}{c}{BCA} & \multicolumn{3}{c}{PTA} & \multicolumn{3}{c}{DOTA} \\
\cmidrule(lr){3-5} \cmidrule(lr){6-8} \cmidrule(lr){9-11} \cmidrule(lr){12-14}
 & & no filter & + \textsc{Persist} & + OATTA$^\dagger$ & no filter & + \textsc{Persist} & + OATTA$^\dagger$ & no filter & + \textsc{Persist} & + OATTA$^\dagger$ & no filter & + \textsc{Persist} & + OATTA$^\dagger$ \\
\midrule
IN-A & {\scriptsize\textit{0.17}} & 51.5 & \textbf{53.3}\,\dgain{+1.8} & 51.9\,\dzero{+0.4} & 50.9 & \textbf{52.8}\,\dgain{+1.9} & 51.4\,\dgain{+0.5} & 51.3 & \textbf{52.3}\,\dgain{+1.0} & 51.5\,\dzero{+0.2} & 53.0 & \textbf{54.3}\,\dgain{+1.3} & 53.2\,\dzero{+0.2} \\
IN-V2 & {\scriptsize\textit{0.00}} & 62.7 & \textbf{62.6}\,\dzero{-0.1} & \textbf{62.6}\,\dzero{-0.1} & 62.3 & \textbf{62.3}\,\dzero{+0.0} & \textbf{62.3}\,\dzero{+0.0} & 63.0 & \textbf{63.0}\,\dzero{+0.0} & \textbf{63.0}\,\dzero{+0.0} & 62.9 & \textbf{62.9}\,\dzero{+0.0} & 62.8\,\dzero{-0.1} \\
IN-R & {\scriptsize\textit{0.54}} & 78.0 & \textbf{85.4}\,\dgain{+7.4} & 80.8\,\dgain{+2.8} & 77.5 & \textbf{83.9}\,\dgain{+6.4} & 78.9\,\dgain{+1.4} & 77.2 & \textbf{81.9}\,\dgain{+4.7} & 78.7\,\dgain{+1.5} & 78.9 & \textbf{84.4}\,\dgain{+5.5} & 80.9\,\dgain{+2.0} \\
IN-S & {\scriptsize\textit{0.14}} & 50.0 & \textbf{51.4}\,\dgain{+1.4} & 50.1\,\dzero{+0.1} & 48.6 & \textbf{49.8}\,\dgain{+1.2} & 48.6\,\dzero{+0.0} & 50.4 & \textbf{51.2}\,\dgain{+0.8} & 50.4\,\dzero{+0.0} & 51.5 & \textbf{52.0}\,\dgain{+0.5} & 51.5\,\dzero{+0.0} \\
\rowcolor{gray!15}\textit{Avg} &  & 60.5 & \textbf{63.2}\,\dgain{+2.7} & 61.4\,\dgain{+0.9} & 59.8 & \textbf{62.2}\,\dgain{+2.4} & 60.3\,\dgain{+0.5} & 60.5 & \textbf{62.1}\,\dgain{+1.6} & 60.9\,\dzero{+0.4} & 61.6 & \textbf{63.4}\,\dgain{+1.8} & 62.1\,\dgain{+0.5} \\
\midrule
Aircraft & {\scriptsize\textit{0.05}} & 25.2 & \textbf{25.3}\,\dzero{+0.1} & 25.2\,\dzero{+0.0} & 25.1 & \textbf{25.2}\,\dzero{+0.1} & 25.1\,\dzero{+0.0} & 25.7 & \textbf{25.8}\,\dzero{+0.1} & 25.7\,\dzero{+0.0} & 26.4 & \textbf{26.4}\,\dzero{+0.0} & \textbf{26.4}\,\dzero{+0.0} \\
Caltech & {\scriptsize\textit{0.17}} & 94.2 & \textbf{94.3}\,\dzero{+0.1} & \textbf{94.3}\,\dzero{+0.1} & 93.7 & \textbf{93.6}\,\dzero{-0.1} & \textbf{93.6}\,\dzero{-0.1} & 94.6 & \textbf{94.7}\,\dzero{+0.1} & \textbf{94.7}\,\dzero{+0.1} & 94.4 & \textbf{94.5}\,\dzero{+0.1} & 94.4\,\dzero{+0.0} \\
Cars & {\scriptsize\textit{0.09}} & 67.2 & \textbf{67.6}\,\dzero{+0.4} & 67.2\,\dzero{+0.0} & 66.7 & \textbf{67.0}\,\dzero{+0.3} & 66.7\,\dzero{+0.0} & 69.1 & \textbf{69.5}\,\dzero{+0.4} & 69.1\,\dzero{+0.0} & 70.3 & \textbf{70.6}\,\dzero{+0.3} & 70.3\,\dzero{+0.0} \\
DTD & {\scriptsize\textit{0.27}} & 45.9 & \textbf{47.3}\,\dgain{+1.4} & 46.1\,\dzero{+0.2} & 44.1 & \textbf{45.1}\,\dgain{+1.0} & 44.1\,\dzero{+0.0} & 47.7 & \textbf{48.5}\,\dgain{+0.8} & 47.8\,\dzero{+0.1} & 47.9 & \textbf{49.0}\,\dgain{+1.1} & 47.9\,\dzero{+0.0} \\
EuroSAT & {\scriptsize\textit{0.99}} & 61.7 & \textbf{71.7}\,\dgain{+10.0} & 68.9\,\dgain{+7.2} & 40.7 & \textbf{46.2}\,\dgain{+5.5} & 41.8\,\dgain{+1.1} & 51.4 & \textbf{56.4}\,\dgain{+5.0} & 55.5\,\dgain{+4.1} & 61.7 & \textbf{66.9}\,\dgain{+5.2} & 66.8\,\dgain{+5.1} \\
Flowers & {\scriptsize\textit{0.06}} & 71.7 & \textbf{71.6}\,\dzero{-0.1} & \textbf{71.6}\,\dzero{-0.1} & 70.7 & \textbf{70.7}\,\dzero{+0.0} & \textbf{70.7}\,\dzero{+0.0} & 74.9 & \textbf{75.0}\,\dzero{+0.1} & 74.9\,\dzero{+0.0} & 75.1 & \textbf{75.3}\,\dzero{+0.2} & 75.2\,\dzero{+0.1} \\
Food & {\scriptsize\textit{0.72}} & 86.1 & \textbf{93.5}\,\dgain{+7.4} & 90.0\,\dgain{+3.9} & 85.8 & \textbf{92.6}\,\dgain{+6.8} & 88.9\,\dgain{+3.1} & 86.3 & \textbf{91.3}\,\dgain{+5.0} & 88.7\,\dgain{+2.4} & 86.9 & \textbf{93.1}\,\dgain{+6.2} & 90.1\,\dgain{+3.2} \\
Pets & {\scriptsize\textit{0.69}} & 89.7 & \textbf{93.6}\,\dgain{+3.9} & 91.3\,\dgain{+1.6} & 88.6 & \textbf{91.3}\,\dgain{+2.7} & 88.6\,\dzero{+0.0} & 91.2 & \textbf{94.5}\,\dgain{+3.3} & 93.3\,\dgain{+2.1} & 92.3 & \textbf{95.4}\,\dgain{+3.1} & 94.1\,\dgain{+1.8} \\
SUN & {\scriptsize\textit{0.13}} & 67.7 & \textbf{68.7}\,\dgain{+1.0} & 67.7\,\dzero{+0.0} & 66.5 & \textbf{67.5}\,\dgain{+1.0} & 66.6\,\dzero{+0.1} & 69.1 & \textbf{69.8}\,\dgain{+0.7} & 69.2\,\dzero{+0.1} & 69.8 & \textbf{70.7}\,\dgain{+0.9} & 69.9\,\dzero{+0.1} \\
UCF & {\scriptsize\textit{0.07}} & 71.0 & \textbf{71.0}\,\dzero{+0.0} & 70.6\,\dloss{-0.4} & 67.9 & \textbf{67.6}\,\dzero{-0.3} & 67.5\,\dloss{-0.4} & 73.6 & \textbf{73.6}\,\dzero{+0.0} & \textbf{73.6}\,\dzero{+0.0} & 72.7 & \textbf{72.7}\,\dzero{+0.0} & 72.5\,\dzero{-0.2} \\
\rowcolor{gray!15}\textit{Avg} &  & 68.0 & \textbf{70.4}\,\dgain{+2.4} & 69.3\,\dgain{+1.3} & 65.0 & \textbf{66.7}\,\dgain{+1.7} & 65.4\,\dzero{+0.4} & 68.3 & \textbf{69.9}\,\dgain{+1.6} & 69.2\,\dgain{+0.9} & 69.7 & \textbf{71.5}\,\dgain{+1.8} & 70.7\,\dgain{+1.0} \\
\midrule
CIFAR-10-C & {\scriptsize\textit{0.99}} & 64.4 & \textbf{79.1}\,\dgain{+14.7} & 76.9\,\dgain{+12.5} & 57.7 & \textbf{68.7}\,\dgain{+11.0} & 61.6\,\dgain{+3.9} & 58.7 & \textbf{68.4}\,\dgain{+9.7} & 67.8\,\dgain{+9.1} & 65.2 & \textbf{77.5}\,\dgain{+12.3} & \textbf{77.5}\,\dgain{+12.3} \\
CIFAR-100-C & {\scriptsize\textit{0.37}} & 37.9 & \textbf{40.7}\,\dgain{+2.8} & 37.9\,\dzero{+0.0} & 36.5 & \textbf{38.3}\,\dgain{+1.8} & 25.5\,\dloss{-11.0} & 36.8 & \textbf{38.5}\,\dgain{+1.7} & 36.9\,\dzero{+0.1} & 39.1 & \textbf{41.4}\,\dgain{+2.3} & 38.7\,\dloss{-0.4} \\
ImageNet-C & {\scriptsize\textit{0.13}} & 29.0 & \textbf{30.0}\,\dgain{+1.0} & 29.0\,\dzero{+0.0} & 27.6 & \textbf{28.1}\,\dgain{+0.5} & 27.0\,\dloss{-0.6} & 27.4 & \textbf{27.9}\,\dgain{+0.5} & 27.4\,\dzero{+0.0} & 28.5 & \textbf{29.1}\,\dgain{+0.6} & 28.3\,\dzero{-0.2} \\
\bottomrule
\end{tabular}}
\end{table*}

\noindent\textbf{Stream generator} We follow the Dirichlet stream generator of RoTTA~\cite{rotta}. The stream is divided into $K=\min(C,100)$ consecutive slots. For each class, a symmetric Dirichlet distribution with concentration $\gamma$ is used to divide the shuffled test images among the $K$ slots, giving one contiguous chunk of same class images per slot. Within each slot, the chunks of the different classes are then ordered randomly per slot.  A smaller $\gamma$ concentrates each class into fewer slots, producing longer runs of consecutive images with the same label.

\subsection{TTA Adapters}\label{sec:tta_adapters}
We re-implemented the four TTA VLM adapters from their official code and describe them in the notation of \cref{eq:adapter}: the state $\mathcal M_t$, how the state is updated, and how the posterior $\mathbf q_t$ is computed, with zero-shot logits $\mathbf z_t=\tau\mathbf W\mathbf f_t$. The official code of TDA and DOTA averages augmented views of each image on the ImageNet datasets. However, we use each image with no augmentations for every method and dataset, as stated in the main paper. We used the per dataset constants published by the authors, and the default values of the official code where none are available, as for BCA on the corruption datasets.

\textbf{TDA~\cite{tda}} maintains a positive cache of up to three features and a negative cache of up to two features per class, assigned based on the zero-shot pseudo-labels $\arg\max_c q^0_t(c)$. Before prediction, the current feature $\mathbf f_t$ is added to the positive cache if its prediction entropy is lower than the one with the highest entropy from the cache. It is added to the negative cache with the same rule if its normalised entropy  lies in $(0.2, 0.5)$. The prediction posterior is computed as $\mathbf q_t=\operatorname{softmax}(\mathbf z_t+\mathbf a^+_t-\mathbf a^-_t)$, where $\mathbf a^+_t$ and $\mathbf a^-_t$ denote the positive and negative cache affinities, respectively. Each affinity is computed as $a\exp\!\big(-b\,(1-\cos(\mathbf f_t,\mathbf f'))\big)$ for a cached feature $\mathbf f'$ and $a$ and $b$ are the hyperparameters.

\textbf{BCA~\cite{bca}} maintains class embeddings $\mathbf U$, initialised with the text embeddings $\mathbf W$, and a $C\times C$ prior matrix $\mathbf V$, initialised to the identity. It computes the prediction posterior as $\mathbf q_t\propto\mathbf V^\top\operatorname{softmax}(\tau\mathbf U\mathbf f_t)$. After prediction, it selects the most likely class $\hat c=\arg\max_c q_t(c)$. If $q_t(\hat c)$ exceeds $\theta_1$, the embedding of $\hat c$ is updated towards $\mathbf f_t$ and renormalised; if it exceeds $\theta_2$, the corresponding row of $\mathbf V$ is updated towards $\mathbf q_t$. Both updates use running means with per-class counts initialised to $n_1$ and $n_2$. We follow the official code, which sets two thresholds ($\theta_1$, $\theta_2$) and two constants ($n_1$, $n_2$) per dataset.

\textbf{PTA}~\cite{pta} maintains a prototype $\boldsymbol\phi_c$ per class, initialised to zero, and also the refined class embeddings $\mathbf P$, initialised with the text embeddings $\mathbf W$. Before the prediction, the prototype of each class $c$ with a zero-shot probability $q^0_t(c)\geq 0.1$ is updated as 
\begin{equation*}
\boldsymbol\phi_c\gets(1-\beta_c)\,\boldsymbol\phi_c+\beta_c\,\mathbf f_t,\quad \beta_c=1-e^{-q^0_t(c)/h}
\end{equation*}
with temperature $h$, and the refined embeddings are updated as 
\begin{equation*}
\mathbf P\gets\operatorname{norm}\!\big(0.01\,\mathbf P+0.99\,\boldsymbol\Phi\big),
\end{equation*}
where $\boldsymbol\Phi$ denotes the stacked prototypes of all the classes and $\operatorname{norm}$ normalises each row.
It then computes the prediction posterior as $\mathbf q_t=\operatorname{softmax}(\mathbf z_t+\tau\mathbf P\mathbf f_t)$.

\textbf{DOTA}~\cite{dota} maintains a Gaussian distribution of the features for each class, with mean $\bar{\mathbf f}_c$, covariance $\boldsymbol\Sigma_c$ and a soft count $n_c$. They are initialised as $\bar{\mathbf f}_c=0.001\cdot\mathbf 1$, $\boldsymbol\Sigma_c=\sigma\mathbf I$ and $n_c=1$. It first computes the prediction posterior as
\begin{gather*}
\mathbf q_t=\operatorname{softmax}(\mathbf z_t+\lambda_t\mathbf g_t),\\
g_t(c)=\mathbf f_t^\top\boldsymbol\Lambda\bar{\mathbf f}_c-\tfrac12\bar{\mathbf f}_c^\top\boldsymbol\Lambda\bar{\mathbf f}_c,
\end{gather*}
where $\boldsymbol\Lambda=\big((1-\epsilon)\tfrac1C\sum_c\boldsymbol\Sigma_c+\epsilon\mathbf I\big)^{-1}$, and $\lambda_t=\min\{r\,\tfrac1C\sum_c n_c,\ \eta\}$ weights the Gaussian logits, growing at rate $r$ with the counts up to a maximum of $\eta$. After the prediction, every class is updated with its zero-shot probability $q^0_t(c)$ as the weight,
\begin{gather*}
\bar{\mathbf f}_c\gets\frac{n_c\bar{\mathbf f}_c+q^0_t(c)\,\mathbf f_t}{n_c+q^0_t(c)},\\
\boldsymbol\Sigma_c\gets\frac{n_c\boldsymbol\Sigma_c+q^0_t(c)\,\mathbf d_c\mathbf d_c^\top}{n_c+q^0_t(c)},\\
n_c\gets n_c+q^0_t(c),
\end{gather*}
where $\mathbf d_c=\mathbf f_t-\bar{\mathbf f}_c$ is the deviation of the feature from the class mean before its update. We follow its official code where the counts start at $1$ and $\lambda_t$ grows with the mean of the counts $n_c$.

\begin{table*}[t]
\footnotesize\setlength{\tabcolsep}{2.5pt}
\centering
\caption{Same as \cref{tab:adapter_d1} on the Dirichlet stream with $\gamma=0.01$.}
\label{tab:adapter_d001}
\resizebox{\linewidth}{!}{%
\begin{tabular}{lrrrrrrrrrrrrr}
\toprule
Dataset & \textit{stay} & \multicolumn{3}{c}{TDA} & \multicolumn{3}{c}{BCA} & \multicolumn{3}{c}{PTA} & \multicolumn{3}{c}{DOTA} \\
\cmidrule(lr){3-5} \cmidrule(lr){6-8} \cmidrule(lr){9-11} \cmidrule(lr){12-14}
 & & no filter & + \textsc{Persist} & + OATTA$^\dagger$ & no filter & + \textsc{Persist} & + OATTA$^\dagger$ & no filter & + \textsc{Persist} & + OATTA$^\dagger$ & no filter & + \textsc{Persist} & + OATTA$^\dagger$ \\
\midrule
IN-A & {\scriptsize\textit{0.87}} & 51.2 & \textbf{73.9}\,\dgain{+22.7} & 56.8\,\dgain{+5.6} & 50.6 & \textbf{78.6}\,\dgain{+28.0} & 66.2\,\dgain{+15.6} & 50.0 & \textbf{58.7}\,\dgain{+8.7} & 53.6\,\dgain{+3.6} & 52.5 & \textbf{66.8}\,\dgain{+14.3} & 61.2\,\dgain{+8.7} \\
IN-V2 & {\scriptsize\textit{0.63}} & 62.6 & \textbf{75.5}\,\dgain{+12.9} & 64.4\,\dgain{+1.8} & 62.2 & \textbf{76.1}\,\dgain{+13.9} & 64.9\,\dgain{+2.7} & 62.3 & \textbf{67.0}\,\dgain{+4.7} & 63.6\,\dgain{+1.3} & 62.9 & \textbf{74.7}\,\dgain{+11.8} & 65.3\,\dgain{+2.4} \\
IN-R & {\scriptsize\textit{0.96}} & 77.7 & \textbf{96.7}\,\dgain{+19.0} & 88.1\,\dgain{+10.4} & 77.2 & \textbf{96.7}\,\dgain{+19.5} & 78.7\,\dgain{+1.5} & 74.8 & \textbf{86.3}\,\dgain{+11.5} & 81.4\,\dgain{+6.6} & 78.4 & \textbf{92.7}\,\dgain{+14.3} & 88.0\,\dgain{+9.6} \\
IN-S & {\scriptsize\textit{0.89}} & 49.7 & \textbf{70.6}\,\dgain{+20.9} & 50.0\,\dzero{+0.3} & 48.4 & \textbf{69.5}\,\dgain{+21.1} & 49.5\,\dgain{+1.1} & 49.1 & \textbf{59.9}\,\dgain{+10.8} & 49.3\,\dzero{+0.2} & 50.8 & \textbf{58.3}\,\dgain{+7.5} & 52.0\,\dgain{+1.2} \\
\rowcolor{gray!15}\textit{Avg} &  & 60.3 & \textbf{79.2}\,\dgain{+18.9} & 64.8\,\dgain{+4.5} & 59.6 & \textbf{80.2}\,\dgain{+20.6} & 64.8\,\dgain{+5.2} & 59.1 & \textbf{68.0}\,\dgain{+8.9} & 62.0\,\dgain{+2.9} & 61.1 & \textbf{73.1}\,\dgain{+12.0} & 66.6\,\dgain{+5.5} \\
\midrule
Aircraft & {\scriptsize\textit{0.85}} & 25.5 & \textbf{32.5}\,\dgain{+7.0} & 31.7\,\dgain{+6.2} & 24.8 & \textbf{34.1}\,\dgain{+9.3} & 30.2\,\dgain{+5.4} & 25.3 & \textbf{30.5}\,\dgain{+5.2} & 29.0\,\dgain{+3.7} & 26.0 & \textbf{33.8}\,\dgain{+7.8} & 33.2\,\dgain{+7.2} \\
Caltech & {\scriptsize\textit{0.83}} & 94.2 & \textbf{96.3}\,\dgain{+2.1} & 95.6\,\dgain{+1.4} & 93.5 & \textbf{96.6}\,\dgain{+3.1} & 95.8\,\dgain{+2.3} & 93.9 & \textbf{95.9}\,\dgain{+2.0} & 95.0\,\dgain{+1.1} & 94.2 & \textbf{96.5}\,\dgain{+2.3} & 95.6\,\dgain{+1.4} \\
Cars & {\scriptsize\textit{0.88}} & 67.2 & \textbf{80.4}\,\dgain{+13.2} & 73.6\,\dgain{+6.4} & 66.0 & \textbf{79.9}\,\dgain{+13.9} & 70.9\,\dgain{+4.9} & 66.8 & \textbf{78.1}\,\dgain{+11.3} & 72.4\,\dgain{+5.6} & 69.4 & \textbf{81.5}\,\dgain{+12.1} & 76.4\,\dgain{+7.0} \\
DTD & {\scriptsize\textit{0.91}} & 46.0 & 58.2\,\dgain{+12.2} & \textbf{59.3}\,\dgain{+13.3} & 44.2 & \textbf{57.4}\,\dgain{+13.2} & 56.2\,\dgain{+12.0} & 46.8 & \textbf{51.8}\,\dgain{+5.0} & 50.4\,\dgain{+3.6} & 47.3 & 56.7\,\dgain{+9.4} & \textbf{58.5}\,\dgain{+11.2} \\
EuroSAT & {\scriptsize\textit{1.00}} & 55.4 & \textbf{63.9}\,\dgain{+8.5} & 63.3\,\dgain{+7.9} & 36.2 & \textbf{39.1}\,\dgain{+2.9} & 38.4\,\dgain{+2.2} & 46.0 & \textbf{50.5}\,\dgain{+4.5} & 49.9\,\dgain{+3.9} & 57.0 & 61.0\,\dgain{+4.0} & \textbf{61.9}\,\dgain{+4.9} \\
Flowers & {\scriptsize\textit{0.82}} & 71.9 & \textbf{76.6}\,\dgain{+4.7} & 75.3\,\dgain{+3.4} & 70.5 & \textbf{75.2}\,\dgain{+4.7} & 75.1\,\dgain{+4.6} & 72.9 & \textbf{77.6}\,\dgain{+4.7} & 76.3\,\dgain{+3.4} & 74.4 & \textbf{78.1}\,\dgain{+3.7} & 77.3\,\dgain{+2.9} \\
Food & {\scriptsize\textit{0.98}} & 86.0 & \textbf{98.4}\,\dgain{+12.4} & 96.1\,\dgain{+10.1} & 85.7 & \textbf{98.6}\,\dgain{+12.9} & 93.2\,\dgain{+7.5} & 84.1 & \textbf{93.0}\,\dgain{+8.9} & 90.6\,\dgain{+6.5} & 86.5 & \textbf{97.1}\,\dgain{+10.6} & 94.9\,\dgain{+8.4} \\
Pets & {\scriptsize\textit{0.96}} & 89.0 & \textbf{96.8}\,\dgain{+7.8} & 94.2\,\dgain{+5.2} & 88.4 & \textbf{96.1}\,\dgain{+7.7} & 92.5\,\dgain{+4.1} & 88.4 & \textbf{94.9}\,\dgain{+6.5} & 93.4\,\dgain{+5.0} & 91.1 & \textbf{97.4}\,\dgain{+6.3} & 95.8\,\dgain{+4.7} \\
SUN & {\scriptsize\textit{0.89}} & 67.4 & \textbf{85.0}\,\dgain{+17.6} & 68.8\,\dgain{+1.4} & 66.3 & \textbf{85.6}\,\dgain{+19.3} & 68.3\,\dgain{+2.0} & 67.3 & \textbf{77.0}\,\dgain{+9.7} & 71.8\,\dgain{+4.5} & 69.3 & \textbf{82.3}\,\dgain{+13.0} & 74.5\,\dgain{+5.2} \\
UCF & {\scriptsize\textit{0.87}} & 69.9 & \textbf{79.0}\,\dgain{+9.1} & 75.1\,\dgain{+5.2} & 67.8 & \textbf{75.2}\,\dgain{+7.4} & 73.8\,\dgain{+6.0} & 70.3 & \textbf{75.7}\,\dgain{+5.4} & 73.3\,\dgain{+3.0} & 71.6 & \textbf{77.0}\,\dgain{+5.4} & 74.9\,\dgain{+3.3} \\
\rowcolor{gray!15}\textit{Avg} &  & 67.3 & \textbf{76.7}\,\dgain{+9.4} & 73.3\,\dgain{+6.0} & 64.3 & \textbf{73.8}\,\dgain{+9.5} & 69.4\,\dgain{+5.1} & 66.2 & \textbf{72.5}\,\dgain{+6.3} & 70.2\,\dgain{+4.0} & 68.7 & \textbf{76.1}\,\dgain{+7.4} & 74.3\,\dgain{+5.6} \\
\midrule
CIFAR-10-C & {\scriptsize\textit{1.00}} & 60.8 & 74.1\,\dgain{+13.3} & \textbf{78.0}\,\dgain{+17.2} & 52.5 & \textbf{59.7}\,\dgain{+7.2} & 56.5\,\dgain{+4.0} & 54.3 & 62.4\,\dgain{+8.1} & \textbf{63.7}\,\dgain{+9.4} & 62.8 & 74.3\,\dgain{+11.5} & \textbf{78.6}\,\dgain{+15.8} \\
CIFAR-100-C & {\scriptsize\textit{0.94}} & 37.5 & \textbf{57.1}\,\dgain{+19.6} & 45.0\,\dgain{+7.5} & 36.2 & \textbf{55.1}\,\dgain{+18.9} & 54.3\,\dgain{+18.1} & 35.9 & \textbf{46.7}\,\dgain{+10.8} & 39.1\,\dgain{+3.2} & 38.9 & \textbf{53.4}\,\dgain{+14.5} & 46.0\,\dgain{+7.1} \\
ImageNet-C & {\scriptsize\textit{0.89}} & 29.0 & \textbf{50.8}\,\dgain{+21.8} & 29.5\,\dgain{+0.5} & 27.5 & \textbf{46.3}\,\dgain{+18.8} & 30.1\,\dgain{+2.6} & 27.1 & \textbf{36.2}\,\dgain{+9.1} & 27.2\,\dzero{+0.1} & 28.5 & \textbf{40.8}\,\dgain{+12.3} & 29.7\,\dgain{+1.2} \\
\bottomrule
\end{tabular}}
\end{table*}

\begin{table*}[t]
\footnotesize\setlength{\tabcolsep}{2.5pt}
\centering
\caption{Comparison of plugging in \textsc{Persist} and OATTA$^\dagger$ on the four TTA adapters on the i.i.d.\ stream. Accuracy of each adapter alone and with each filter, and the change relative to the adapter, mean of three seeds; corruption suites: mean over the fifteen corruptions. \dgain{Green}: gain of at least $0.5$ points; \dloss{red}: loss of more than $0.3$ points. \textbf{Bold}: best. $^\dagger$: re-implemented.}
\label{tab:adapter_iid}
\resizebox{\linewidth}{!}{%
\begin{tabular}{lrrrrrrrrrrrrr}
\toprule
Dataset & \textit{stay} & \multicolumn{3}{c}{TDA} & \multicolumn{3}{c}{BCA} & \multicolumn{3}{c}{PTA} & \multicolumn{3}{c}{DOTA} \\
\cmidrule(lr){3-5} \cmidrule(lr){6-8} \cmidrule(lr){9-11} \cmidrule(lr){12-14}
 & & no filter & + \textsc{Persist} & + OATTA$^\dagger$ & no filter & + \textsc{Persist} & + OATTA$^\dagger$ & no filter & + \textsc{Persist} & + OATTA$^\dagger$ & no filter & + \textsc{Persist} & + OATTA$^\dagger$ \\
\midrule
IN-A & {\scriptsize\textit{0.01}} & 51.6 & 51.5\,\dzero{-0.1} & \textbf{51.6}\,\dzero{+0.0} & 50.9 & 50.8\,\dzero{-0.1} & \textbf{50.9}\,\dzero{+0.0} & 51.1 & \textbf{51.1}\,\dzero{+0.0} & \textbf{51.1}\,\dzero{+0.0} & 52.7 & \textbf{52.7}\,\dzero{+0.0} & \textbf{52.7}\,\dzero{+0.0} \\
IN-V2 & {\scriptsize\textit{0.00}} & 62.8 & \textbf{62.8}\,\dzero{+0.0} & 62.7\,\dzero{-0.1} & 62.3 & \textbf{62.3}\,\dzero{+0.0} & 62.2\,\dzero{-0.1} & 62.7 & \textbf{62.7}\,\dzero{+0.0} & \textbf{62.7}\,\dzero{+0.0} & 62.9 & \textbf{62.9}\,\dzero{+0.0} & \textbf{62.9}\,\dzero{+0.0} \\
IN-R & {\scriptsize\textit{0.01}} & 78.0 & \textbf{78.0}\,\dzero{+0.0} & 77.9\,\dzero{-0.1} & 77.5 & \textbf{77.5}\,\dzero{+0.0} & \textbf{77.5}\,\dzero{+0.0} & 77.2 & \textbf{77.2}\,\dzero{+0.0} & \textbf{77.2}\,\dzero{+0.0} & 78.8 & \textbf{78.8}\,\dzero{+0.0} & \textbf{78.8}\,\dzero{+0.0} \\
IN-S & {\scriptsize\textit{0.00}} & 50.1 & \textbf{50.1}\,\dzero{+0.0} & \textbf{50.1}\,\dzero{+0.0} & 48.6 & \textbf{48.6}\,\dzero{+0.0} & \textbf{48.6}\,\dzero{+0.0} & 50.3 & \textbf{50.3}\,\dzero{+0.0} & \textbf{50.3}\,\dzero{+0.0} & 51.4 & \textbf{51.4}\,\dzero{+0.0} & 51.3\,\dzero{-0.1} \\
\rowcolor{gray!15}\textit{Avg} &  & 60.6 & \textbf{60.6}\,\dzero{+0.0} & \textbf{60.6}\,\dzero{+0.0} & 59.8 & \textbf{59.8}\,\dzero{+0.0} & \textbf{59.8}\,\dzero{+0.0} & 60.3 & \textbf{60.3}\,\dzero{+0.0} & \textbf{60.3}\,\dzero{+0.0} & 61.5 & \textbf{61.5}\,\dzero{+0.0} & 61.4\,\dzero{-0.1} \\
\midrule
Aircraft & {\scriptsize\textit{0.01}} & 25.2 & \textbf{25.2}\,\dzero{+0.0} & \textbf{25.2}\,\dzero{+0.0} & 25.2 & \textbf{25.2}\,\dzero{+0.0} & 25.1\,\dzero{-0.1} & 25.9 & \textbf{25.9}\,\dzero{+0.0} & \textbf{25.9}\,\dzero{+0.0} & 26.1 & \textbf{26.1}\,\dzero{+0.0} & \textbf{26.1}\,\dzero{+0.0} \\
Caltech & {\scriptsize\textit{0.03}} & 94.1 & 94.0\,\dzero{-0.1} & \textbf{94.1}\,\dzero{+0.0} & 93.7 & \textbf{93.7}\,\dzero{+0.0} & \textbf{93.7}\,\dzero{+0.0} & 94.6 & 94.6\,\dzero{+0.0} & \textbf{94.7}\,\dzero{+0.1} & 94.3 & \textbf{94.3}\,\dzero{+0.0} & \textbf{94.3}\,\dzero{+0.0} \\
Cars & {\scriptsize\textit{0.01}} & 67.4 & \textbf{67.4}\,\dzero{+0.0} & 67.3\,\dzero{-0.1} & 66.8 & \textbf{66.8}\,\dzero{+0.0} & 66.7\,\dzero{-0.1} & 69.0 & \textbf{69.0}\,\dzero{+0.0} & \textbf{69.0}\,\dzero{+0.0} & 69.9 & \textbf{69.9}\,\dzero{+0.0} & \textbf{69.9}\,\dzero{+0.0} \\
DTD & {\scriptsize\textit{0.02}} & 45.6 & \textbf{45.6}\,\dzero{+0.0} & \textbf{45.6}\,\dzero{+0.0} & 44.2 & \textbf{44.2}\,\dzero{+0.0} & \textbf{44.2}\,\dzero{+0.0} & 47.5 & \textbf{47.5}\,\dzero{+0.0} & \textbf{47.5}\,\dzero{+0.0} & 47.7 & \textbf{47.7}\,\dzero{+0.0} & \textbf{47.7}\,\dzero{+0.0} \\
EuroSAT & {\scriptsize\textit{0.10}} & 61.9 & \textbf{61.9}\,\dzero{+0.0} & 61.3\,\dloss{-0.6} & 40.5 & \textbf{40.5}\,\dzero{+0.0} & 38.4\,\dloss{-2.1} & 61.5 & \textbf{61.5}\,\dzero{+0.0} & 61.2\,\dzero{-0.3} & 63.2 & \textbf{63.2}\,\dzero{+0.0} & 63.1\,\dzero{-0.1} \\
Flowers & {\scriptsize\textit{0.01}} & 71.3 & \textbf{71.3}\,\dzero{+0.0} & \textbf{71.3}\,\dzero{+0.0} & 70.6 & \textbf{70.6}\,\dzero{+0.0} & \textbf{70.6}\,\dzero{+0.0} & 74.7 & \textbf{74.7}\,\dzero{+0.0} & 74.6\,\dzero{-0.1} & 75.0 & \textbf{75.0}\,\dzero{+0.0} & \textbf{75.0}\,\dzero{+0.0} \\
Food & {\scriptsize\textit{0.01}} & 86.1 & \textbf{86.1}\,\dzero{+0.0} & 86.0\,\dzero{-0.1} & 85.8 & \textbf{85.8}\,\dzero{+0.0} & 85.6\,\dzero{-0.2} & 86.3 & \textbf{86.3}\,\dzero{+0.0} & 86.2\,\dzero{-0.1} & 86.9 & \textbf{86.9}\,\dzero{+0.0} & \textbf{86.9}\,\dzero{+0.0} \\
Pets & {\scriptsize\textit{0.03}} & 89.9 & \textbf{89.8}\,\dzero{-0.1} & \textbf{89.8}\,\dzero{-0.1} & 88.6 & \textbf{88.6}\,\dzero{+0.0} & 88.2\,\dloss{-0.4} & 91.2 & \textbf{91.2}\,\dzero{+0.0} & \textbf{91.2}\,\dzero{+0.0} & 92.0 & \textbf{92.0}\,\dzero{+0.0} & \textbf{92.0}\,\dzero{+0.0} \\
SUN & {\scriptsize\textit{0.00}} & 67.7 & \textbf{67.6}\,\dzero{-0.1} & \textbf{67.6}\,\dzero{-0.1} & 66.4 & \textbf{66.4}\,\dzero{+0.0} & \textbf{66.4}\,\dzero{+0.0} & 69.1 & \textbf{69.1}\,\dzero{+0.0} & \textbf{69.1}\,\dzero{+0.0} & 69.7 & \textbf{69.7}\,\dzero{+0.0} & \textbf{69.7}\,\dzero{+0.0} \\
UCF & {\scriptsize\textit{0.01}} & 70.8 & \textbf{70.8}\,\dzero{+0.0} & 70.5\,\dzero{-0.3} & 67.8 & \textbf{67.7}\,\dzero{-0.1} & \textbf{67.7}\,\dzero{-0.1} & 73.2 & \textbf{73.2}\,\dzero{+0.0} & 73.0\,\dzero{-0.2} & 72.6 & \textbf{72.6}\,\dzero{+0.0} & 72.5\,\dzero{-0.1} \\
\rowcolor{gray!15}\textit{Avg} &  & 68.0 & \textbf{68.0}\,\dzero{+0.0} & 67.9\,\dzero{-0.1} & 65.0 & \textbf{64.9}\,\dzero{-0.1} & 64.7\,\dzero{-0.3} & 69.3 & \textbf{69.3}\,\dzero{+0.0} & 69.2\,\dzero{-0.1} & 69.8 & \textbf{69.7}\,\dzero{-0.1} & \textbf{69.7}\,\dzero{-0.1} \\
\midrule
CIFAR-10-C & {\scriptsize\textit{0.10}} & 65.1 & \textbf{65.0}\,\dzero{-0.1} & 63.6\,\dloss{-1.5} & 58.1 & \textbf{58.0}\,\dzero{-0.1} & 54.6\,\dloss{-3.5} & 64.8 & \textbf{64.8}\,\dzero{+0.0} & 64.2\,\dloss{-0.6} & 65.8 & \textbf{65.7}\,\dzero{-0.1} & 64.9\,\dloss{-0.9} \\
CIFAR-100-C & {\scriptsize\textit{0.01}} & 37.9 & \textbf{37.9}\,\dzero{+0.0} & 37.7\,\dzero{-0.2} & 36.5 & \textbf{36.5}\,\dzero{+0.0} & 29.7\,\dloss{-6.8} & 36.7 & \textbf{36.7}\,\dzero{+0.0} & \textbf{36.7}\,\dzero{+0.0} & 39.1 & \textbf{39.1}\,\dzero{+0.0} & 38.5\,\dloss{-0.6} \\
ImageNet-C & {\scriptsize\textit{0.00}} & 29.1 & \textbf{29.1}\,\dzero{+0.0} & 29.0\,\dzero{-0.1} & 27.6 & \textbf{27.6}\,\dzero{+0.0} & 26.9\,\dloss{-0.7} & 27.4 & \textbf{27.4}\,\dzero{+0.0} & \textbf{27.4}\,\dzero{+0.0} & 28.5 & \textbf{28.5}\,\dzero{+0.0} & 28.2\,\dzero{-0.3} \\
\bottomrule
\end{tabular}}
\end{table*}

\subsection{Baseline Filters}

\textbf{OATTA$^\dagger$}~\cite{oatta} is the method closest to ours. Like \textsc{Persist}, it is a Bayesian filter on the posterior prediction of a base model that models the transition between consecutive labels, which makes it the direct baseline for our method on how the transition is modelled and estimated. It differs from \textsc{Persist} in three ways. It estimates a full $C\times C$ transition matrix, with $C(C-1)$ free parameters instead of the single $\rho$. It estimates this matrix from the prediction posterior that it filters, which for an adapter can change with the adapter's state. However, \textsc{Persist} estimates $\rho$ only from the frozen zero-shot posteriors. Finally, it uses a gate to suppress the transition prior when it does not help, for example on shuffled streams, whereas \textsc{Persist} relies on its estimate of $\rho$ approaching zero. OATTA has not been studied for VLMs, and no code is public, so we re-implement it from its equations.

It maintains transition counts in the matrix $\mathbf N_t\in\mathbb R^{C\times C}$ and a class marginal $\bar{\boldsymbol\pi}_t$, initialised to $\mathbf N_0=\kappa\mathbf I$, where $\kappa$ sets the initial weight of self-transitions, and $\bar{\boldsymbol\pi}_0=\tfrac1C\mathbf 1$. It first computes a prior from the counts up to $t-1$, normalising each row to sum to one after adding $10^{-3}$ to every entry so that no transition has probability zero, and filters the base posterior with it,
\begin{gather*}
\hat{\mathbf A}_t=\operatorname{RowNorm}(\mathbf N_{t-1}+10^{-3}),\\
\boldsymbol\pi_t=\hat{\mathbf A}_t^\top\mathbf p_{t-1},\\
\tilde{\mathbf p}_t\propto\boldsymbol\pi_t\odot\mathbf q_t.
\end{gather*}
A gate then compares this prior with the class marginal through the log-likelihood ratio averaged over a window of $L$ images,
\begin{equation*}
\ell_t=\Big(1-\tfrac1L\Big)\ell_{t-1}+\tfrac1L\Big(\log\langle\mathbf q_t,\boldsymbol\pi_t\rangle-\log\langle\mathbf q_t,\bar{\boldsymbol\pi}_{t-1}\rangle\Big),
\end{equation*}
and the filtered posterior is $\mathbf p_t=\omega_t\tilde{\mathbf p}_t+(1-\omega_t)\mathbf q_t$ with gate weight $\omega_t=\operatorname{sigmoid}(\ell_t/\tau_g)$ and temperature $\tau_g$. After the prediction, the counts are updated from consecutive posteriors of the base, weighted by their confidence $w_t=\exp(-H(\mathbf q_t)/\tau_e)$, where $H$ is the entropy and $\tau_e$ a temperature, and with forgetting rate $\beta$ and the class marginal is updated with a rate $\delta$,
\begin{gather*}
\mathbf N_t=(1-\beta w_t)\,\mathbf N_{t-1}+\beta w_t\,\mathbf q_{t-1}\mathbf q_t^\top,\\
\bar{\boldsymbol\pi}_t=(1-\delta)\,\bar{\boldsymbol\pi}_{t-1}+\delta\,\mathbf q_t.
\end{gather*}

As the constants were not made public, we select $\kappa\in\{1,10\}$, $\beta\in\{0.01,0.05\}$ and $\delta\in\{0.01,0.001\}$ by a grid search on ImageNet-A, DTD, EuroSAT and CIFAR-100-C. We fixed the selection rule before the search. Among the configurations whose worst change on an i.i.d.\ stream is at least $-0.5$ points, we take the one with the highest mean gain on the persistent streams, and otherwise the one with the smallest i.i.d.\ loss. This selection rule prioritises safety on i.i.d.\ streams, a requirement for any filter, and then maximises the gain under persistence. Final values chosen are $\kappa=10$, $\beta=0.01$, $\delta=0.01$, $L=100$, $\tau_g=0.05$ and $\tau_e=1$.

\textbf{LAME}~\cite{lame} adapts the predictions of a batch of images such that images with similar features receive similar labels. It therefore tests whether the gains of \textsc{Persist} could also come from feature similarity alone. LAME was designed for batches, so for our batch size one setting LAME is applied to a sliding window of the last $64$ images. For each image in the window, we find its $k=5$ most similar images, measured by the Euclidean distance between their L2-normalised features. It then iteratively refines the class probabilities of each image towards those of its neighbours, while keeping them close to the original prediction,
\begin{equation*}
\mathbf Y\gets\operatorname{softmax}(\log\mathbf Q+\mathbf G\mathbf Y),
\end{equation*}
where the rows of $\mathbf Q$ are the original posteriors of the images in the window, $\mathbf G$ is the binary affinity matrix of neighbours, and $\mathbf Y$, initialised to $\mathbf Q$, holds the adjusted posteriors after $5$ iterations. The filtered posterior $\mathbf p_t$ is the row of $\mathbf Y$ corresponding to the newest image. The first six images on the stream, for which the window contains at most $k+1$ images, are left unchanged.

\textbf{EMA0.9} averages the prediction posteriors over time with a fixed weight, without estimating persistence,
\begin{gather*}
\mathbf p_1=\mathbf q_1,\\
\mathbf p_t=0.9\,\mathbf p_{t-1}+0.1\,\mathbf q_t.
\end{gather*}

\section{Additional Results} \label{sec:additional-res}

\paragraph{TTA adapters on other streams} \Cref{tab:adapter_d1,tab:adapter_d001} present the details of the adapters with the Dirichlet streams with $\gamma=1$ and $\gamma=0.01$, and \cref{tab:adapter_iid} with the i.i.d.\ stream. On the $\gamma=1$ stream, \textsc{Persist} changes the accuracy of the adapters by $-0.3$ to $+14.7$ points, with the largest gains on the datasets whose streams have the highest stay probability, such as EuroSAT, Food and CIFAR-10-C. On this stream, OATTA$^\dagger$ is not better than \textsc{Persist}, and for example, loses $11.0$ points accuracy on CIFAR-100-C with BCA. With strong persistence ($\gamma=0.01$), \textsc{Persist} improves every adapter and OATTA$^\dagger$ has a higher average gain on CIFAR-10-C which has few classes and a high stay probability.

\paragraph{Additional streams}\label{res:other_streams}

\Cref{tab:supp_sweep} extends the three Dirichlet streams of the main paper to other values of $\gamma$. The gain of \textsc{Persist} grows steadily as $\gamma$ decreases, from $2.3$ to $14.4$ points on CLIP-ZS and in the same way with every adapter. On average, \textsc{Persist} stays ahead of OATTA$^\dagger$ and LAME on CLIP-ZS at every $\gamma$.

\begin{table}[t]
\footnotesize\setlength{\tabcolsep}{2.5pt}
\centering
\caption{Change in accuracy on Dirichlet streams for different values of $\gamma$, average over the fourteen natural-shift datasets (three seeds each). \textit{stay}: avg measured stay probability. CLIP-ZS with each filter, and TTA adapter with only \textsc{Persist}. \dgain{Green}: gain of at least $0.5$ points; \dloss{red}: loss of more than $0.3$ points. \textbf{Bold}: best filter on CLIP-ZS. $^\dagger$: re-implemented.}
\label{tab:supp_sweep}
\resizebox{\linewidth}{!}{%
\begin{tabular}{lrrrrrrrr}
\toprule
 & & \multicolumn{3}{c}{CLIP-ZS} & TDA & BCA & PTA & DOTA \\
\cmidrule(lr){3-5} \cmidrule(lr){6-6} \cmidrule(lr){7-7} \cmidrule(lr){8-8} \cmidrule(lr){9-9}
$\gamma$ & \textit{stay} & + \textsc{Persist} & + OATTA$^\dagger$ & + LAME & + \textsc{Persist} & + \textsc{Persist} & + \textsc{Persist} & + \textsc{Persist} \\
\midrule
1 & {\scriptsize\textit{0.29}} & \dgain{\textbf{+2.3}} & \dgain{+0.7} & \dloss{-0.8} & \dgain{+2.5} & \dgain{+1.9} & \dgain{+1.6} & \dgain{+1.8} \\
0.3 & {\scriptsize\textit{0.44}} & \dgain{\textbf{+4.0}} & \dgain{+1.0} & \dzero{+0.2} & \dgain{+4.2} & \dgain{+3.5} & \dgain{+2.6} & \dgain{+2.9} \\
0.1 & {\scriptsize\textit{0.62}} & \dgain{\textbf{+6.7}} & \dgain{+2.1} & \dgain{+2.1} & \dgain{+6.6} & \dgain{+6.3} & \dgain{+4.1} & \dgain{+4.8} \\
0.03 & {\scriptsize\textit{0.79}} & \dgain{\textbf{+10.0}} & \dgain{+4.6} & \dgain{+5.0} & \dgain{+9.8} & \dgain{+9.7} & \dgain{+5.9} & \dgain{+7.2} \\
0.01 & {\scriptsize\textit{0.88}} & \dgain{\textbf{+12.4}} & \dgain{+5.6} & \dgain{+7.3} & \dgain{+12.1} & \dgain{+12.6} & \dgain{+7.1} & \dgain{+8.7} \\
0.003 & {\scriptsize\textit{0.93}} & \dgain{\textbf{+13.7}} & \dgain{+6.1} & \dgain{+8.9} & \dgain{+13.1} & \dgain{+14.4} & \dgain{+7.7} & \dgain{+9.6} \\
0.001 & {\scriptsize\textit{0.95}} & \dgain{\textbf{+14.4}} & \dgain{+6.2} & \dgain{+9.6} & \dgain{+13.5} & \dgain{+14.9} & \dgain{+7.8} & \dgain{+10.1} \\
\bottomrule
\end{tabular}}
\end{table}

We also evaluate \textsc{Persist} on blocked streams, a simple form of temporally correlated stream~\cite{note} in which the length of the runs is set directly. A blocked stream is built from runs of consecutive images of one class. The length of each run is drawn uniformly from $\{1,\dots,B\}$, and its class is drawn in proportion to the number of images of that class not yet in the stream. With $B=10$ and $B=50$, the measured stay probability is $0.76$ to $0.83$ and $0.88$ to $0.96$, depending on the dataset. As reported in \cref{tab:supp_blocked}, \textsc{Persist} improves CLIP-ZS on every dataset, by $9.7$ points on average over the $14$ datasets with $B=10$ and $14.0$ points with $B=50$, compared to the $2.8$ and $5.9$ points for OATTA$^\dagger$ respectively. OATTA$^\dagger$ is more accurate only on DTD with $B=50$, and lowers the accuracy on EuroSAT on both the streams.

\begin{table*}[]
\footnotesize\setlength{\tabcolsep}{3pt}
\centering
\caption{CLIP-ZS with \textsc{Persist} and OATTA$^\dagger$ on blocked streams with maximum run length $B=10$ and $B=50$. Accuracy and change relative to CLIP-ZS, mean of three seeds. \textit{stay}: measured stay probability. \dgain{Green}: gain of at least $0.5$ points; \dloss{red}: loss of more than $0.3$ points. \textbf{Bold}: best per stream and dataset. $^\dagger$: re-implemented.}
\label{tab:supp_blocked}
\resizebox{0.65\textwidth}{!}{%
\begin{tabular}{lrrrrrrr}
\toprule
 & & \multicolumn{3}{c}{Blocked 10} & \multicolumn{3}{c}{Blocked 50} \\
\cmidrule(lr){3-5} \cmidrule(lr){6-8}
Dataset & CLIP-ZS & \textit{stay} & + \textsc{Persist} & + OATTA$^\dagger$ & \textit{stay} & + \textsc{Persist} & + OATTA$^\dagger$ \\
\midrule
IN-A & 50.9 & {\scriptsize\textit{0.80}} & \textbf{71.7}\,\dgain{+20.8} & 58.3\,\dgain{+7.4} & {\scriptsize\textit{0.94}} & \textbf{80.2}\,\dgain{+29.3} & 60.3\,\dgain{+9.4} \\
IN-V2 & 62.3 & {\scriptsize\textit{0.76}} & \textbf{79.2}\,\dgain{+16.9} & 65.1\,\dgain{+2.8} & {\scriptsize\textit{0.88}} & \textbf{84.1}\,\dgain{+21.8} & 65.6\,\dgain{+3.3} \\
IN-R & 77.7 & {\scriptsize\textit{0.82}} & \textbf{91.5}\,\dgain{+13.8} & 84.3\,\dgain{+6.6} & {\scriptsize\textit{0.96}} & \textbf{96.4}\,\dgain{+18.7} & 88.9\,\dgain{+11.2} \\
IN-S & 48.2 & {\scriptsize\textit{0.81}} & \textbf{63.4}\,\dgain{+15.2} & 48.9\,\dgain{+0.7} & {\scriptsize\textit{0.95}} & \textbf{70.2}\,\dgain{+22.0} & 49.1\,\dgain{+0.9} \\
\rowcolor{gray!15}\textit{Avg} & 59.8 &  & \textbf{76.5}\,\dgain{+16.7} & 64.1\,\dgain{+4.3} &  & \textbf{82.7}\,\dgain{+22.9} & 66.0\,\dgain{+6.2} \\
\midrule
Aircraft & 24.8 & {\scriptsize\textit{0.80}} & \textbf{28.7}\,\dgain{+3.9} & 26.5\,\dgain{+1.7} & {\scriptsize\textit{0.94}} & \textbf{33.2}\,\dgain{+8.4} & 33.1\,\dgain{+8.3} \\
Caltech & 93.7 & {\scriptsize\textit{0.81}} & \textbf{96.4}\,\dgain{+2.7} & 95.2\,\dgain{+1.5} & {\scriptsize\textit{0.94}} & \textbf{97.4}\,\dgain{+3.7} & 96.2\,\dgain{+2.5} \\
Cars & 66.7 & {\scriptsize\textit{0.80}} & \textbf{76.5}\,\dgain{+9.8} & 71.1\,\dgain{+4.4} & {\scriptsize\textit{0.95}} & \textbf{81.6}\,\dgain{+14.9} & 72.5\,\dgain{+5.8} \\
DTD & 44.0 & {\scriptsize\textit{0.81}} & \textbf{53.5}\,\dgain{+9.5} & 47.2\,\dgain{+3.2} & {\scriptsize\textit{0.95}} & 57.6\,\dgain{+13.6} & \textbf{59.2}\,\dgain{+15.2} \\
EuroSAT & 48.4 & {\scriptsize\textit{0.83}} & \textbf{52.2}\,\dgain{+3.8} & 43.5\,\dloss{-4.9} & {\scriptsize\textit{0.96}} & \textbf{55.7}\,\dgain{+7.3} & 47.0\,\dloss{-1.4} \\
Flowers & 70.7 & {\scriptsize\textit{0.80}} & \textbf{75.4}\,\dgain{+4.7} & 74.6\,\dgain{+3.9} & {\scriptsize\textit{0.94}} & \textbf{78.2}\,\dgain{+7.5} & 76.6\,\dgain{+5.9} \\
Food & 85.9 & {\scriptsize\textit{0.82}} & \textbf{95.1}\,\dgain{+9.2} & 91.3\,\dgain{+5.4} & {\scriptsize\textit{0.96}} & \textbf{97.9}\,\dgain{+12.0} & 94.8\,\dgain{+8.9} \\
Pets & 89.1 & {\scriptsize\textit{0.82}} & \textbf{93.9}\,\dgain{+4.8} & 91.5\,\dgain{+2.4} & {\scriptsize\textit{0.96}} & \textbf{96.4}\,\dgain{+7.3} & 93.8\,\dgain{+4.7} \\
SUN & 66.2 & {\scriptsize\textit{0.81}} & \textbf{80.5}\,\dgain{+14.3} & 67.7\,\dgain{+1.5} & {\scriptsize\textit{0.95}} & \textbf{86.4}\,\dgain{+20.2} & 68.2\,\dgain{+2.0} \\
UCF & 67.4 & {\scriptsize\textit{0.81}} & \textbf{74.3}\,\dgain{+6.9} & 70.9\,\dgain{+3.5} & {\scriptsize\textit{0.95}} & \textbf{76.6}\,\dgain{+9.2} & 73.4\,\dgain{+6.0} \\
\rowcolor{gray!15}\textit{Avg} & 65.7 &  & \textbf{72.6}\,\dgain{+6.9} & 67.9\,\dgain{+2.2} &  & \textbf{76.1}\,\dgain{+10.4} & 71.5\,\dgain{+5.8} \\
\bottomrule
\end{tabular}}
\end{table*}

We also test \textsc{Persist} on streams built to separate label persistence from other effects, on four datasets (ImageNet-A, DTD, EuroSAT and Cars) and five corruptions of CIFAR-100-C, with CLIP-ZS (\cref{tab:supp_controls}). The labels are used only to build the streams. The five corruptions span the range of CLIP-ZS accuracy on CIFAR-100-C, from $21.8\%$ (Gaussian noise) to $57.2\%$ (brightness), and include three of the five corruptions on which CLIP-ZS is correct on less than $28\%$ of the images.

 In the \emph{feature-sorted} stream, the images are ordered by the projection of their class-centred features on the first principal component, so that consecutive images look alike while their labels are close to independent. In the \emph{drifting-marginal} stream, similar to the drifting label distributions of online label shift~\cite{wu2021,bai2022}, each label is drawn independently from a class distribution that moves linearly between two draws of a Dirichlet distribution with concentration $0.3$ over the length of the stream. \textsc{Persist} changes the accuracy by at most $0.7$ points on every dataset and corruption of these streams. On the feature-sorted stream, the final estimate $\hat\rho_T$ stays below $0.1$, so visual similarity alone does not raise the estimate. On the drifting-marginal stream, the estimate reaches about $0.3$, since nearby labels share the current class distribution. EMA0.9, which smooths with a fixed weight, loses $17.6$ to $26.8$ points on average.

In the \emph{class-dependent} stream, each class $c$ has its own stay probability, drawn uniformly from $[0.3,0.95]$, so a single $\rho$ cannot describe the stream. In the \emph{cycle} streams, the classes follow a fixed random cyclic order in runs of $5$ or $20$ images, so each class is always followed by the same class. In the \emph{sorted, then i.i.d.}\ stream, the first half of the stream is sorted by class and the second half is shuffled. \textsc{Persist} improves the accuracy on each dataset and corruption of these four streams. On the last stream, its estimate returns to about $0.02$ by the end of the stream. \textsc{Persist} therefore reacts to label persistence rather than to visual similarity or a drifting class distribution, and can still help when a single $\rho$ is not sufficient to describe the stream.

\begin{table}[]
\footnotesize\setlength{\tabcolsep}{3pt}
\centering
\caption{CLIP-ZS with \textsc{Persist} and EMA0.9 on control streams. Change in accuracy relative to CLIP-ZS, mean over ImageNet-A, DTD, EuroSAT and Cars, and over five corruptions of CIFAR-100-C (brightness, fog, Gaussian noise, impulse noise and pixelate, severity $5$), three seeds each. \dgain{Green}: gain of at least $0.5$ points; \dloss{red}: loss of more than $0.3$ points.}
\label{tab:supp_controls}
\resizebox{\linewidth}{!}{%
\begin{tabular}{lrrrr}
\toprule
 & \multicolumn{2}{c}{Four datasets} & \multicolumn{2}{c}{CIFAR-100-C} \\
\cmidrule(lr){2-3} \cmidrule(lr){4-5}
Stream & + \textsc{Persist} & + EMA0.9 & + \textsc{Persist} & + EMA0.9 \\
\midrule
\multicolumn{5}{l}{\textit{No label persistence}} \\
i.i.d. & \dzero{+0.0} & \dloss{-26.5} & \dzero{-0.1} & \dloss{-19.6} \\
Feature-sorted & \dzero{-0.1} & \dloss{-26.8} & \dzero{-0.2} & \dloss{-20.0} \\
Drifting marginal & \dzero{+0.3} & \dloss{-23.8} & \dzero{+0.1} & \dloss{-17.6} \\
\midrule
\multicolumn{5}{l}{\textit{Other transition structures}} \\
Class-dependent & \dgain{+6.9} & \dloss{-18.8} & \dgain{+4.9} & \dloss{-9.1} \\
Cycle, runs of 5 & \dgain{+9.7} & \dloss{-21.5} & \dgain{+7.2} & \dloss{-10.2} \\
Cycle, runs of 20 & \dgain{+16.1} & \dgain{+0.8} & \dgain{+14.3} & \dgain{+10.5} \\
Sorted, then i.i.d. & \dgain{+8.3} & \dloss{-5.5} & \dgain{+8.2} & \dgain{+3.7} \\
\bottomrule
\end{tabular}
}
\end{table}

\begin{figure}[]
\centering
\includegraphics[width=\linewidth]{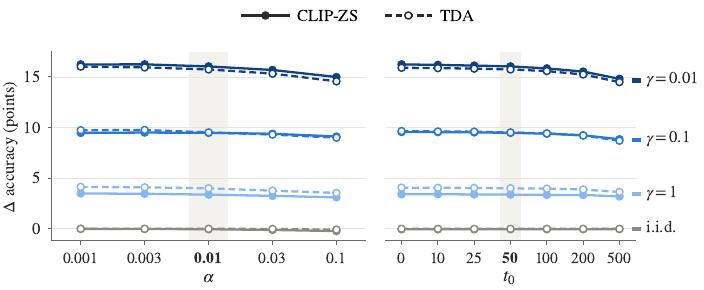}
\caption{Sensitivity of \textsc{Persist} to $\alpha$ and $t_0$, varied one at a time with the other at its default value (shaded). Change in accuracy relative to the base model, mean over ImageNet-A, DTD, EuroSAT and CIFAR-100-C (three seeds; CIFAR-100-C over its fifteen corruptions). Solid: CLIP-ZS; dashed: TDA.}
\label{fig:supp_sensitivity}
\end{figure}

\paragraph{Sensitivity to $\alpha$ and $t_0$}
\Cref{fig:supp_sensitivity} illustrates the sensitivity of \textsc{Persist} to the averaging rate $\alpha$ and the constant $t_0$. We varied one constant at a time and kept the other at its default value. The plots show the change in accuracy averaged over ImageNet-A, DTD, EuroSAT and CIFAR-100-C, the datasets of \cref{tab:backbone}, for CLIP-ZS and TDA. On the i.i.d.\ streams, neither constant changes the performance much and the mean change in accuracy stays within $0.23$ points of zero. On the Dirichlet streams, the gain stays stable for the values of $\alpha\leq 0.03$ and $t_0\leq 200$, where it differs from the default by at most $0.5$ points. Only the largest tested values reduce the gain, on the stream with strong persistence $\gamma=0.01$ by up to $1.2$ points at $\alpha=0.1$ and $1.3$ points at $t_0=500$.

 \paragraph{Filtering BCA's likelihood} BCA's posterior $\mathbf q_t$ already contains its own class prior $\mathbf V$, and \textsc{Persist} adds a temporal prior on top of it. To check whether the two priors interfere, we instead filter BCA's likelihood $\operatorname{softmax}(\tau\mathbf U\mathbf f_t)$, which is its posterior before $\mathbf V$ is applied. On ImageNet-A, DTD and EuroSAT (three seeds), this reduces the gain at $\gamma=0.1$ from $8.3$ to $7.7$ points, and the change on i.i.d.\ streams becomes $-0.34$ instead of $-0.05$ points. Therefore, we filter BCA's final posterior, as reported in the main paper.

\paragraph{Variation across seeds} \label{sec:supp_seeds}
Each seed draws a new stream order, so the gain of \textsc{Persist} could depend on the order that was drawn. Every accuracy in the main paper is an average over three seeds.  To measure this variation, we compute, for every dataset or corruption, base model and stream, the standard deviation over the three seeds of the change in accuracy caused by \textsc{Persist}. \Cref{tab:supp_seeds} gives the median for each stream type.

On i.i.d.\ streams the change varies by a few hundredths of a point, and no single seed changes the accuracy by more than $0.23$ points. On Dirichlet streams, the variation grows with persistence, since longer runs make the gain depend more on the drawn order. The sign of the gain, however, is stable. Whenever the mean gain is at least $0.5$ points, it is positive for every seed in most of the cases.

\begin{table}[]
\centering\footnotesize
\caption{Variation of \textsc{Persist} across seeds: median, over all datasets, corruptions and base models, of the standard deviation over three seeds of the change in accuracy (points).}
\label{tab:supp_seeds}
\begin{tabular}{lc}
\toprule
Stream & Std.\ over seeds \\
\midrule
i.i.d. & $0.02$ \\
Dirichlet, $\gamma=1$ & $0.16$ \\
Dirichlet, $\gamma=0.1$ & $0.27$ \\
Dirichlet, $\gamma=0.01$ & $0.35$ \\
\bottomrule
\end{tabular}
\end{table}

\end{document}